\documentclass[10pt,twocolumn,letterpaper]{article}

\usepackage{cvpr}              

\usepackage{amsmath,amssymb,amsfonts,graphicx,booktabs,array,multirow,float,placeins,xspace,xcolor}

\newcommand{\method}{\textnormal{\textsc{CrowdDirector}}\xspace}
\newcommand{\Rone}{\mathrm{R}@1}
\newcommand{\Rthree}{\mathrm{R}@3}

\newcommand{\notapp}{\ensuremath{\backslash}}

\definecolor{cvprblue}{rgb}{0.21,0.49,0.74}
\usepackage[pagebackref,breaklinks,colorlinks,allcolors=cvprblue]{hyperref}

\def\confName{CVPR}
\def\confYear{2027}

\title{CrowdDirector: Controllable Multi-Human Motion Generation via Sparse Social Coordination}

\author{
Yiming Huang\textsuperscript{1} \quad
Wojciech Zielonka\textsuperscript{2} \quad
Siwei Zhang\textsuperscript{2} \quad
Alexander Richard\textsuperscript{2} \\
Michael Zollh\"ofer\textsuperscript{2} \quad
Lingjie Liu\textsuperscript{1} \\[0.5em]
\textsuperscript{1}University of Pennsylvania  \quad
\textsuperscript{2}Meta
\\[0.5em]
\url{https://yh2371.github.io/crowddirector}
}

\usepackage{lipsum}

\newcommand\blfootnote[1]{%
  \begingroup
  \renewcommand\thefootnote{}\footnote{#1}%
  \addtocounter{footnote}{-1}%
  \endgroup
}

\begin{document}
 \twocolumn[{
 \renewcommand\twocolumn[1][]{#1}
\maketitle
\begin{center}
\captionsetup{type=figure}
     \vspace{-0.5cm}
   \includegraphics[width=\linewidth]{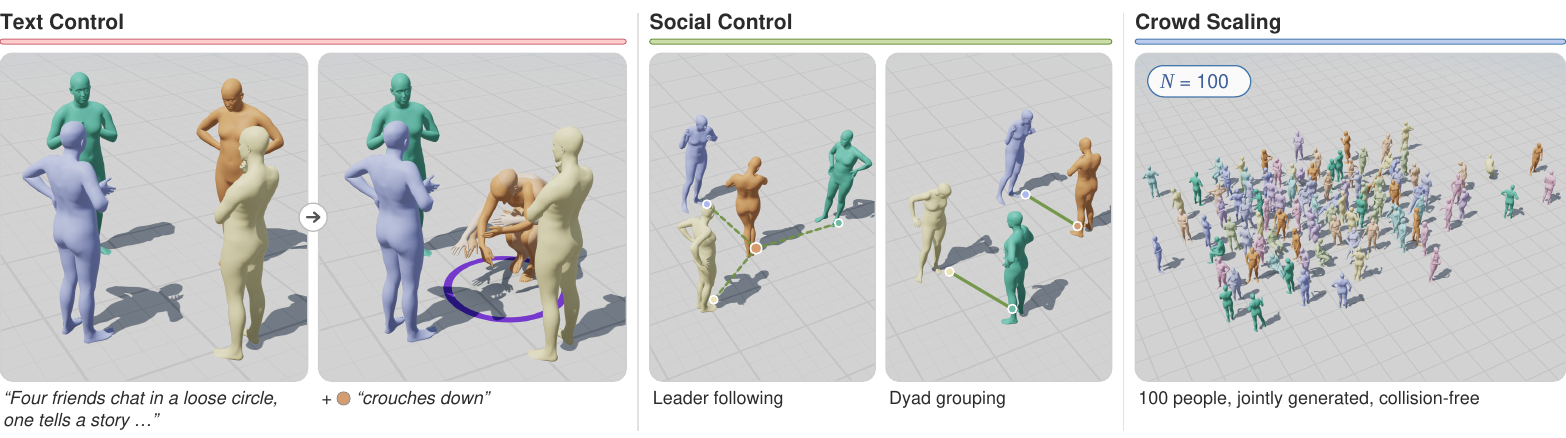}
     \vspace{-0.5cm}
    \captionof{figure}{\method jointly generates full-body multi-human motion under multi-level control. A scene description sets the group's activity, while additional per-person captions give isolated control over specific individuals (left). Pairwise proximity, gaze, and relative bearing commands define social structure (middle). The model generalizes to crowd sizes beyond the training distribution (right).}
\end{center}}
]
\begin{abstract}
Generating multi-person motion requires modeling both individual behavior and group-level social coordination. Existing methods either compose pairwise interactions, limiting global coordination, or jointly generate full-body motion, increasing complexity with group size. Our key insight is that social coordination can be modeled jointly in a compact, socially expressive motion space without jointly synthesizing every person's full-body motion. We introduce \method, a hierarchical generative framework that separates global social coordination from local body motion. In the first stage, SocialDiT, a social diffusion transformer, alternates temporal and social attention to jointly generate compact root, head, and wrist trajectories for all people, capturing spatial relationships and coarse body activities. It supports individual and scene descriptions for semantic guidance, and incorporates relational commands specifying proximity, gaze, and relative orientation into social attention for explicit group control. To bridge global coordination and local motion synthesis, we extract contextual social latents from SocialDiT that complement the explicit trajectories. Together, these trajectories and latents guide BodyDiT, a shared motion prior that generates expressive full-body motion independently for each person. Experiments on Embody3D demonstrate that \method achieves state-of-the-art performance in text-to-motion generation, motion forecasting, and relational control, while scaling to larger crowds and achieving 24.4 FPS for 32-person scenes on a single NVIDIA A100. \blfootnote{All data and models were accessed by and the experiments were performed by the University of Pennsylvania authors.}
\end{abstract}
  
\vspace{-0.3cm}
\section{Introduction}
\label{sec:intro}

Realistic multi-person motion involves both individual behavior and group-level social coordination. Modeling and controlling such interactions is essential for applications in character animation, crowd simulation, and embodied AI~\cite{rempe2023trace,chang2025large,cao2024crowdmogen,li2026interagent,Lionar_2026_CVPR, mpact, wang2024pacer+}.

Existing approaches for multi-person motion generation typically follow two directions. Pairwise interaction models~\cite{liang2024intergen,ruizponce2024in2in} and conditional motion composition~\cite{freemotion2024,Huang_2026_CVPR} accommodate varying numbers of people, but global coordination is mediated through relative interactions or sequential dependencies. More recent approaches jointly generate group motion~\cite{yu2026socialgen,maluleke2025magnet}, capturing broader social relationships at the cost of increasing complexity as the number of people grows. Beyond generating coherent motion, controlling group behavior introduces an additional challenge as individual and group-level motion need to be coordinated within the same generation process.

Prior work in pedestrian trajectory modeling has shown that collective behavior can be captured through spatial relationships and interactions among individual trajectories~\cite{helbing1995social,Alahi_2016_CVPR,gupta2018social}. Inspired by this observation, we propose that global social coordination and local body motion can be modeled at different levels of abstraction. Much of social coordination is reflected in how people relate spatially to others, while detailed body motion depends on individual actions and responses to the surrounding social context. Hence, our key insight is that joint reasoning can focus on compact social dynamics, while individual motion can be generated locally given sufficient social context.

Building on this insight, we introduce \method, a two-stage hierarchical framework that separates global social coordination from local body motion. In the first stage, SocialDiT, a social diffusion transformer, jointly generates compact trajectories of root, head, and wrist motion for all people, capturing spatial relationships and coarse body activities. Alternating temporal and social attention allows the model to reason about individual dynamics and group interactions within this compact representation. By focusing joint reasoning on global motion, SocialDiT provides a unified space for multiple forms of control, including individual and scene descriptions for semantic guidance, relational commands for explicit social coordination, and crowd scale for controlling the group's spatial extent. In particular, we define \emph{relational commands} as directed pairwise constraints specifying proximity, gaze alignment, and relative bearing, with an additional flag distinguishing persistent proximity from an endpoint goal. These commands are incorporated into social attention as per-frame logit biases, allowing them to influence group interactions directly.

However, such compact trajectories alone cannot fully describe individual actions and their social context. To bridge this gap, we extract social latents $\mathbf{z}^i_t$ from SocialDiT's final-layer hidden states through an additional pass over re-noised trajectories, providing contextual information beyond explicit trajectories. In the second stage, BodyDiT, a shared body motion prior, uses both trajectories and social latents to independently generate detailed full-body motion for each person. This decomposition enables coherent collective behavior while preserving expressive individual motion.

On Embody3D~\cite{mclean2025embody3d}, \method achieves state-of-the-art text-to-motion generation and motion forecasting, as well as the most accurate response to relational commands, while generating crowds of 32 to 128 people 6--23$\times$ faster than baselines.

Our contributions are summarized as follows:
\begin{itemize}
    \item We propose a hierarchical framework that separates global social coordination from local body motion, connected through compact trajectories and social latents $\mathbf{z}^i_t$.
    \item We integrate individual and scene descriptions, relational commands, and crowd scale conditioning to enable unified control over both individual motion and collective behavior.
    \item We benchmark \method on Embody3D against retrained multi-person baselines across text-to-motion generation, motion forecasting, social control, and crowd scaling.
\end{itemize}

\begin{figure*}[t]
\centering
\includegraphics[width=\linewidth]{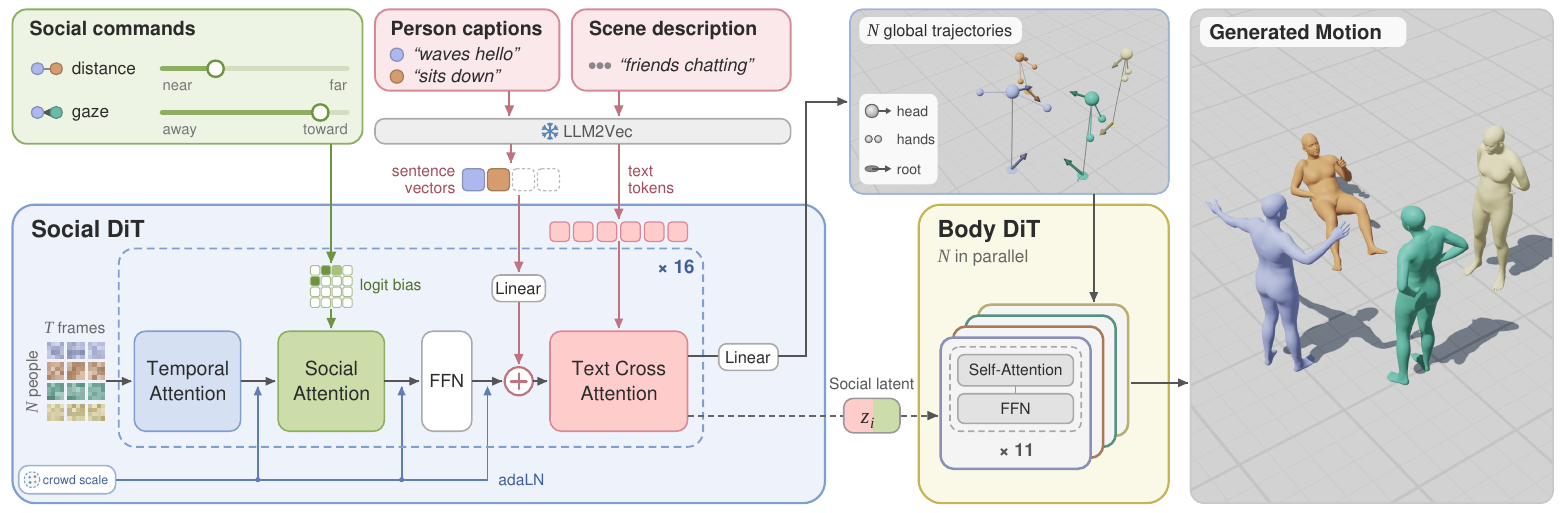}
\vspace{-0.6cm}
\caption{\method decomposes multi-person motion generation into a global stage for social coordination and a local stage for body motion. SocialDiT (Sec.~\ref{sec:stage1}) jointly denoises global trajectories (ground-projected root position and heading, head orientation, and head and wrist positions) for all people, alternating per-person temporal attention with cross-person social attention. Pairwise relational commands enter as logit biases in social attention, individual captions are added to each person's tokens, and the scene caption is read via cross-attention over its text tokens. An optional crowd scale controls how much space the group covers. One extra pass over the re-noised generated trajectories yields per-frame social latents $\mathbf{z}^i_t$ that capture the context of the group. BodyDiT (Sec.~\ref{sec:stage2}), a local motion prior, then generates each person's full-body motion in parallel from their own trajectory and $\mathbf{z}^i_t$.}
\vspace{-0.5cm}
\label{fig:overview}
\end{figure*}

\section{Related Work}
\label{sec:related}

\paragraph{Multi-person motion generation.}
Prior work on multi-human interaction primarily focuses on jointly generating two-person motion or modeling pairwise actions and reactions~\cite{liang2024intergen,ruizponce2024in2in,xu2024regennet,javed2025intermask, text2interact}. To accommodate larger groups with limited interaction data, several approaches compose multi-person motion from pretrained individual or pairwise priors~\cite{freemotion2024,Huang_2026_CVPR,xu2025multi,ota2025pino}. Others explore coordinated interaction synthesis through explicit planning of pairwise relationships and transitions~\cite{chang2025large}. More recent methods jointly model collective motion through unified social representations or multi-agent diffusion~\cite{yu2026socialgen,maluleke2025magnet}. While pairwise composition offers flexibility in group size, it may overlook dependencies across the entire group, whereas joint generation faces increasing complexity when modeling full-body motion for larger groups. Our approach instead captures global social coordination through compact trajectories, enabling joint group reasoning while generating detailed body motion independently using a shared motion prior.

\paragraph{Social behavior modeling.}
Social interactions have been extensively studied in pedestrian trajectory modeling, where collective behavior is characterized through spatial relationships among agents. Early approaches use social forces and learned pooling mechanisms~\cite{helbing1995social,Alahi_2016_CVPR,gupta2018social}, while subsequent methods employ social attention, interaction graphs, and geometric representations to capture dynamic dependencies~\cite{yuan2021agent,xu2023eqmotion,Shi_2023_ICCV,kim2024higher,wong2024socialcircle,chen2025socialmoif}. Beyond trajectory forecasting, controllable pedestrian animation combines trajectory generation with individual motion controllers to synthesize crowd locomotion~\cite{rempe2023trace}. Related studies in physics-based character control model coordinated interactions via physical constraints, interaction graphs, and shared policies~\cite{zhang2023simulation,gao2024coohoi,li2026interagent,Lionar_2026_CVPR}. These works suggest that trajectories and relational features effectively capture collective behavior, though their applications largely focus on pedestrian navigation or task-specific interactions. We extend this perspective to general multi-person motion generation, using compact social trajectories and social latents to guide expressive full-body motion beyond locomotion.

\paragraph{Controllable motion generation.}
Controllable human motion synthesis has been explored through language conditioning~\cite{petrovich2022temos,tevet2023mdm,zhang2023t2mgpt,huang2024controllable, guo2024momask, zhao2025dartcontrol, jiang2023motiongpt}, compositional motion priors~\cite{shafir2024human}, and explicit pose or spatial constraints~\cite{wang2024intercontrol,xie2024omnicontrol,Zhang_2025, starke2023motion, wan2024tlcontrol, Kimodo2026}. Other approaches separate global trajectories from local body motion to enable structured motion control and reconstruction~\cite{Zhang_2024_CVPR,rempe2023trace}. 
Extending controllability to multiple people, recent methods employ spatial guidance and semantic planning to coordinate individual motion and group configurations~\cite{freemotion2024,ota2025pino,cao2024crowdmogen}. However, these approaches often rely on manually specified trajectory or keyframe constraints or explicit planning with LLMs. Our framework instead integrates individual and scene descriptions, relational commands, and crowd scale conditioning as an intuitive interface for users to control both individual behavior and collective social dynamics.
\vspace{-0.2cm}

\section{Method}
\label{sec:method}

\method separates \emph{where} people are from \emph{how} their bodies move (Fig.~\ref{fig:overview}). Global social structure, such as spatial relationships and relative orientations, is compact but requires joint reasoning across people, whereas detailed body motion depends primarily on individual trajectories, motion semantics, and surrounding social context. Motivated by this distinction, we formulate a hierarchical generation framework (Sec.~\ref{sec:formulation}) consisting of a global social diffusion model (Sec.~\ref{sec:stage1}), which jointly generates trajectories conditioned on individual and scene descriptions, relational commands, and crowd scale, and a local body motion prior (Sec.~\ref{sec:stage2}), which generates full-body SMPL-X motion independently for each person from their trajectory and a social latent read from the global model. We then describe the training curriculum and data augmentation (Sec.~\ref{sec:training}), followed by inference and autoregressive rollout (Sec.~\ref{sec:rollout}).

\subsection{Problem Formulation}
\label{sec:formulation}

Given $N$ people over $T$ frames, we aim to generate neutral-shape SMPL-X~\cite{pavlakos2019smplx} motions $\mathbf{M}=\{\mathbf{M}^i\}_{i=1}^N$, where $\mathbf{M}^i=\{\mathbf{m}^i_t\}_{t=1}^T$. Optional conditioning includes captions $\mathbf{c}=(\{c^i\}_{i=1}^N,c_s)$, comprising per-person captions $c^i$ and a scene caption $c_s$, time-varying relational commands $\mathcal{G}=\{\mathcal{G}_t\}_{t=1}^T$, and crowd scale $s$. Each motion state $\mathbf{m}^i_t\in\mathbb{R}^{447}$ contains root translation and rotation, rotations of 21 body and 30 finger joints, and positions and velocities of 22 body joints. All motions share a scene frame centered at the group's initial centroid, with the first person's initial heading aligned to a canonical axis. Rotations use the 6D representation~\cite{zhou2019rotation}.

To separate social coordination from individual body motion, we represent global social dynamics with compact trajectories $\mathbf{X}=\{\mathbf{X}^i\}_{i=1}^N$, where $\mathbf{X}^i=\{\mathbf{x}^i_t\}_{t=1}^T$. For each person $i$ at frame $t$, we define a ground frame $\mathbf{G}^i_t=(\mathbf{p}^i_t,\mathbf{H}^i_t)$ by projecting the root onto the floor, where $\mathbf{p}^i_t\in\mathbb{R}^2$ is the ground position and $\mathbf{H}^i_t$ is the yaw-only root rotation~\cite{holdenpfnn,maluleke2025magnet}. The root pose is thus decomposed into this ground frame, root height, and relative tilt $\tilde{\mathbf{R}}^i_t$, with the full root rotation $\mathbf{R}^i_t=\mathbf{H}^i_t\tilde{\mathbf{R}}^i_t$. Each trajectory state $\mathbf{x}^i_t\in\mathbb{R}^{23}$ contains $\mathbf{G}^i_t$, head orientation in the scene frame, and head and wrist positions relative to $\mathbf{G}^i_t$~\cite{jiang2022avatarposer}. SocialDiT (Sec.~\ref{sec:stage1}) jointly generates these trajectories to capture global movement and coarse upper-body activity, while remaining motion details, including root height, tilt, and body joint rotations, are modeled locally by the BodyDiT (Sec.~\ref{sec:stage2}) for each person. 

Both stages are trained using flow matching with velocity prediction~\cite{lipman2023flowmatching,liu2023flow}. Given a data sample $\mathbf{Y}_1$, Gaussian noise $\mathbf{Y}_0\sim\mathcal{N}(\mathbf{0},\mathbf{I})$, and flow time $\tau\sim\mathcal{U}(0,1)$, we interpolate $\mathbf{Y}_\tau=(1-\tau)\mathbf{Y}_0+\tau\mathbf{Y}_1$ and minimize:
\begin{equation}
\small
\mathcal{L}_{\mathrm{flow}}=
\mathbb{E}_{\mathbf{Y}_0,\mathbf{Y}_1,\tau}
\left[
\left\|\mathbf{v}_\theta(\mathbf{Y}_\tau,\tau;\mathbf{cond})
-(\mathbf{Y}_1-\mathbf{Y}_0)\right\|_2^2
\right]
\label{eq:flow}
\end{equation}
where $\mathbf{cond}$ denotes the conditioning signals.

\subsection{Global SocialDiT}
\label{sec:stage1}

SocialDiT is a diffusion transformer~\cite{peebles2023scalable} with 16 blocks (Fig.~\ref{fig:overview}) that jointly generates group trajectories $\mathbf{X}$. To capture individual motion dynamics and group interactions, each block alternates temporal attention within each person's trajectory and social attention across people at each frame. Temporal rotary embeddings encode motion progression, while 2D rotary embeddings (RoPE)~\cite{su2024roformer, heo2024rotary} based on ground positions capture relative spatial relationships. We omit person-index embeddings so the model remains permutation equivariant to person ordering and supports varying group sizes.

\paragraph{Relational commands.}
At each frame $t$, the relational commands $\mathcal{G}_t=\{\mathbf{e}^{ij}_t\mid m^{ij}_t=1\}$ specify relations for selected directed pairs of people, where the mask $m^{ij}_t\in\{0,1\}$ indicates whether the command from $i$ to $j$ is specified at frame $t$. Let $\mathbf{u}^{ij}_t$ be the unit direction from $i$ to $j$ on the ground plane. Proximity is $\rho^{ij}_t=\exp(-\|\mathbf{p}^j_t-\mathbf{p}^i_t\|/\delta)$, with $\delta=1.5$\,m. Gaze alignment $a^{ij}_t$ is the cosine between $i$'s ground-projected head direction and $\mathbf{u}^{ij}_t$, and the bearing $\beta^{ij}_t$ is the angle of $\mathbf{u}^{ij}_t$ in $i$'s ground frame $\mathbf{G}^i_t$. A flag $f^{ij}_t\in\{0,1\}$ distinguishes a persistent proximity command, which holds at every frame, from an endpoint goal, which specifies the proximity to reach by the end of the window. These components form the command:
\[
\mathbf{e}^{ij}_t=
\bigl(\rho^{ij}_t,a^{ij}_t,\cos\beta^{ij}_t,\sin\beta^{ij}_t,f^{ij}_t\bigr)^\top\in\mathbb{R}^{5}
\]
During training, we derive relational commands from ground-truth relationships and randomly mask them per pair to simulate user input (Supp.~\ref{sec:supp_social}). We inject these commands as biases into social attention:
\begin{equation}
\mathbf{A}^{ij}_t=
\operatorname{entmax}_{1.5,j}\left(
\frac{\tilde{\mathbf{q}}^{i\top}_t\tilde{\mathbf{k}}^j_t}{\sqrt{d_h}}
+m^{ij}_t\,b_{\theta}(\mathbf{e}^{ij}_t)
\right)
\label{eq:socialattention}
\end{equation}
where $\tilde{\mathbf{q}}^i_t,\tilde{\mathbf{k}}^j_t$ are queries and keys, $d_h$ is the attention head dimension, and $b_{\theta}$ is a zero-initialized, layer-specific MLP that maps each relation to a bias term per attention head. We use 1.5-entmax~\cite{peters2019entmax} to encourage selective attention over relevant people as group size increases.

\paragraph{Crowd scale.}
We define the crowd radius $r$ as the 95th percentile of distances $\lVert\mathbf{p}^i_t-\bar{\mathbf{p}}_t\rVert_2$ across all people and frames, where $\bar{\mathbf{p}}_t=\frac{1}{N}\sum_i\mathbf{p}^i_t$ is the per-frame centroid. Crowd scale is defined as the log-scaled radius: 
\begin{equation}
s=\ln\max(r,\,r_{\min}),\qquad r_{\min}=0.5\,\text{m}.
\label{eq:radius}
\end{equation}
A Fourier embedding of $s$ is projected through a zero-initialized MLP and added to the diffusion timestep embedding to modulate all transformer blocks via adaptive layer normalization.

\paragraph{Semantic conditioning.}
We encode individual and scene captions using a frozen LLM2Vec encoder~\cite{behnamghader2024llm2vec}. Individual descriptions are represented by sentence-level embeddings, which are added only to their corresponding person's tokens to preserve person-specific action semantics. In contrast, scene descriptions use token-level embeddings to provide shared context through cross-attention.\\

\noindent We train SocialDiT using the flow matching objective in Eq.~\ref{eq:flow} over group trajectories $\mathbf{X}$, denoted as $\mathcal{L}_{\mathrm{flow}}^{\mathrm{traj}}$, supplemented by temporal and relational losses:
\begin{equation}
\mathcal{L}_{\mathrm{social}}=
\mathcal{L}_{\mathrm{flow}}^{\mathrm{traj}}
+\lambda_{\mathrm{temp}}\mathcal{L}_{\mathrm{temp}}
+\lambda_{\mathrm{rel}}\mathcal{L}_{\mathrm{rel}}
+\lambda_{\mathrm{pair}}\mathcal{L}_{\mathrm{pair}}
\label{eq:socialloss}
\end{equation}
Let $\mathbf{v}_\theta$ denote SocialDiT's predicted flow velocity, from which we obtain the clean trajectory estimate $\hat{\mathbf{X}}=\mathbf{X}_\tau+(1-\tau)\mathbf{v}_\theta$. $\mathcal{L}_{\mathrm{temp}}$ and $\mathcal{L}_{\mathrm{rel}}$ penalize errors in temporal differences and pairwise ground distances between $\hat{\mathbf{X}}$ and the ground truth, weighted by $\tau$. Additionally, $\mathcal{L}_{\mathrm{pair}}$ supervises a lightweight decoder that predicts pairwise relative transformations from SocialDiT's final-layer hidden states. This provides auxiliary relational supervision for the same features used to extract social latents for BodyDiT (Sec.~\ref{sec:stage2}).

\subsection{Local BodyDiT}
\label{sec:stage2}
BodyDiT is an 11-block diffusion transformer that generates each person's full-body motion $\mathbf{M}^i$ independently in a local frame. Specifically, a rigid transform $\mathcal{T}^i$ moves the person's initial ground position to the origin and their initial heading to a canonical axis~\cite{guo2022humanml3d}. The transformed trajectory initializes the ground position and heading channels, while all other channels, including root height and tilt, start from Gaussian noise (see Supp.~\ref{sec:supp_repr} for details). Head orientation and head and wrist positions condition BodyDiT through a zero-initialized projection.

\paragraph{Social latent.}
Trajectories specify where a person moves but not what they do. BodyDiT therefore also conditions on social latents $\mathbf{z}^i_t=\mathbf{W}_z(\mathbf{h}^i_t)\in\mathbb{R}^{128}$, projected from SocialDiT's final-layer hidden states $\mathbf{h}^i_t$, which carry each person's action semantics in the context of the group. Specifically, we re-noise the conditioning trajectories $\mathbf{X}$ and perform an additional conditional SocialDiT pass at flow time $\tau_z=0.6$ during inference and $\tau_z\sim\mathcal{U}(0.4,0.8)$ during training. The resulting latents condition BodyDiT through a zero-initialized linear projection $\mathbf{W}_z$. Further extraction details are provided in Supp.~\ref{sec:supp_joint}.\\

\noindent We train BodyDiT with the flow matching objective in Eq.~\ref{eq:flow}, supplemented by kinematic regularization:
\begin{equation}
\mathcal{L}_{\mathrm{body}}=\mathcal{L}_{\mathrm{flow}}^{\mathrm{body}}+\lambda_{\mathrm{kin}}\mathcal{L}_{\mathrm{kin}}
\label{eq:bodyloss}
\end{equation}
$\mathcal{L}_{\mathrm{kin}}$ penalizes errors in joint velocity and root acceleration, as well as foot sliding during ground-truth contact (see Supp.~\ref{sec:supp_body} for details). The final per-person motion consists of the SMPL-X root translation, root rotation, and joint rotations, the redundant channels are discarded. $(\mathcal{T}^i)^{-1}$ maps the generated motion back to the scene frame.

\subsection{Training}
\label{sec:training}
We first pretrain both stages independently using ground-truth trajectories. Since social latents are unavailable during pretraining, BodyDiT instead uses a projected per-person caption embedding, $\mathbf{W}_c(c^i)\in\mathbb{R}^{128}$, as a time-constant pseudo social latent. We then jointly fine-tune both stages, replacing the pseudo latents with SocialDiT's extracted social latents $\mathbf{z}^i_t$. During joint training, we condition BodyDiT on SocialDiT-generated trajectories for half of the scenes to reduce the gap between training and inference (Supp.~\ref{sec:supp_joint}). To preserve individual action semantics, we additionally align each person's temporally pooled social latent with their caption embedding using a symmetric InfoNCE loss~\cite{oord2018representation}, treating other captioned individuals in the batch as negatives. The joint objective is:
\begin{equation}
\mathcal{L}_{\mathrm{joint}}=
\mathcal{L}_{\mathrm{social}}+
\mathcal{L}_{\mathrm{body}}+
\lambda_{\mathrm{NCE}}\mathcal{L}_{\mathrm{NCE}}
\label{eq:jointloss}
\end{equation}
Implementation details are provided in Supp. Tab.~\ref{tab:supp_hparams}.

\paragraph{Data augmentation.}
We augment Embody3D~\cite{mclean2025embody3d} by tiling up to eight scenes to form crowds of up to 32 people, and applying random scaling and jittering to group formations. We also include single-person motions from HumanML3D~\cite{guo2022humanml3d,mahmood2019amass} training set as standalone single person scenes or replacements for up to two participants in multi-person scenes, preserving the replaced participants' initial positions and headings. Following augmentation, we recompute relational commands, pair-decoder targets, and crowd scale, and discard scene captions for tiled or replaced scenes. We randomly drop captions, relational commands, and crowd scale to support independent conditioning and classifier-free guidance~\cite{ho2021classifierfree} (see Supp.~\ref{sec:supp_dropout}).

\subsection{Inference and Long Sequences}
\label{sec:rollout}
SocialDiT uses classifier-free guidance with sequential conditioning on captions, relational commands, and crowd scale. Given nested condition sets $\mathcal{C}_0=\varnothing\subset\mathcal{C}_1=\{\mathbf{c}\}\subset\mathcal{C}_2=\{\mathbf{c},\mathcal{G}\}\subset\mathcal{C}_3=\{\mathbf{c},\mathcal{G},s\}$, the guided velocity is:
\begin{equation}
\hat v = v_{\mathcal{C}_0}+\textstyle\sum_{k=1}^{3} w_k\,(v_{\mathcal{C}_k}-v_{\mathcal{C}_{k-1}})
\end{equation}
where each $w_k$ controls the contribution of the newly added condition. We use $w_1=2.5$ for text-to-motion generation, $w_3=1.5$ for crowd scaling, and $w_k=1$ otherwise, omitting unavailable conditions. Sampling uses 16 and 32 Euler steps for SocialDiT and BodyDiT, respectively. For crowd-scaling experiments, optional collision guidance enforces a minimum separation $d_{\min}$ by correcting overlapping ground positions in the clean estimate $\hat{\mathbf{X}}$ and adjusting the predicted velocity accordingly. For sequences exceeding the training window, we generate frames autoregressively, conditioning each window on a fixed 40-frame history from the previous one while allowing control signals to vary between windows. Further details are provided in Supp.~\ref{sec:supp_infer}.

\providecommand{\ci}[1]{{\tiny$\pm$#1}}
\providecommand{\Rtwo}{\mathrm{R@2}}

\begin{table*}[t]
\centering
\scriptsize
\setlength{\tabcolsep}{2.2pt}
\resizebox{\textwidth}{!}{%
\begin{tabular}{@{}l*{12}{c}@{}}
\toprule
& \multicolumn{6}{c}{Person TMR} & \multicolumn{6}{c}{Scene TMR} \\
\cmidrule(lr){2-7}\cmidrule(l){8-13}
Method & $\Rone\uparrow$ & $\Rtwo\uparrow$ & $\Rthree\uparrow$ & $\mathrm{MM}\downarrow$ & $\mathrm{FID}\downarrow$ & $\mathrm{Div.}\rightarrow$ & $\Rone\uparrow$ & $\Rtwo\uparrow$ & $\Rthree\uparrow$ & $\mathrm{MM}\downarrow$ & $\mathrm{FID}\downarrow$ & $\mathrm{Div.}\rightarrow$ \\
\midrule
Ground Truth & 0.396 & 0.584 & 0.691 & 1.067 & 0.043 & 1.336 & 0.271 & 0.448 & 0.570 & 0.940 & 0.019 & 1.333 \\
\midrule
MAGNet~\cite{maluleke2025magnet} & 0.174\ci{.004} & 0.290\ci{.005} & \underline{0.379}\ci{.005} & 1.256\ci{.002} & 0.400\ci{.004} & \underline{1.260}\ci{.007} & 0.110\ci{.006} & 0.200\ci{.007} & 0.279\ci{.008} & 1.282\ci{.004} & 0.887\ci{.014} & 0.970\ci{.012} \\
FreeMotion~\cite{freemotion2024} & \textbf{0.178}\ci{.004} & \underline{0.292}\ci{.004} & 0.378\ci{.005} & 1.261\ci{.002} & 0.359\ci{.003} & 1.246\ci{.006} & 0.103\ci{.005} & 0.192\ci{.008} & 0.269\ci{.010} & 1.345\ci{.003} & 1.079\ci{.012} & 0.814\ci{.016} \\
ComMDM~\cite{shafir2024human} & 0.140\ci{.005} & 0.254\ci{.005} & 0.352\ci{.006} & \underline{1.215}\ci{.002} & \underline{0.310}\ci{.003} & 1.245\ci{.008} & 0.161\ci{.009} & 0.285\ci{.010} & 0.385\ci{.010} & 1.129\ci{.007} & 0.325\ci{.010} & 1.255\ci{.012} \\
SocialGen~\cite{yu2026socialgen} & 0.163\ci{.005} & 0.278\ci{.005} & 0.369\ci{.006} & 1.237\ci{.003} & 0.330\ci{.003} & 1.247\ci{.010} & \underline{0.205}\ci{.007} & \underline{0.353}\ci{.009} & \underline{0.465}\ci{.010} & \underline{1.036}\ci{.006} & \textbf{0.204}\ci{.005} & \underline{1.270}\ci{.013} \\
\midrule
\method & \underline{0.176}\ci{.005} & \textbf{0.308}\ci{.006} & \textbf{0.414}\ci{.005} & \textbf{1.196}\ci{.002} & \textbf{0.188}\ci{.002} & \textbf{1.319}\ci{.006} & \textbf{0.229}\ci{.008} & \textbf{0.395}\ci{.010} & \textbf{0.523}\ci{.010} & \textbf{1.013}\ci{.005} & \underline{0.222}\ci{.008} & \textbf{1.283}\ci{.008} \\
\bottomrule
\end{tabular}%
}
\vspace{-0.3cm}
\caption{Text-to-motion generation on Embody3D, evaluated with person- and scene-level TMR over 20 seeds. Results are reported as mean $\pm$ standard deviation. Best and second-best results are bold and underlined.}
\label{tab:text_tmr}
\end{table*}

\begin{figure*}[t]
\vspace{-0.2cm}
\centering
\includegraphics[width=\linewidth]{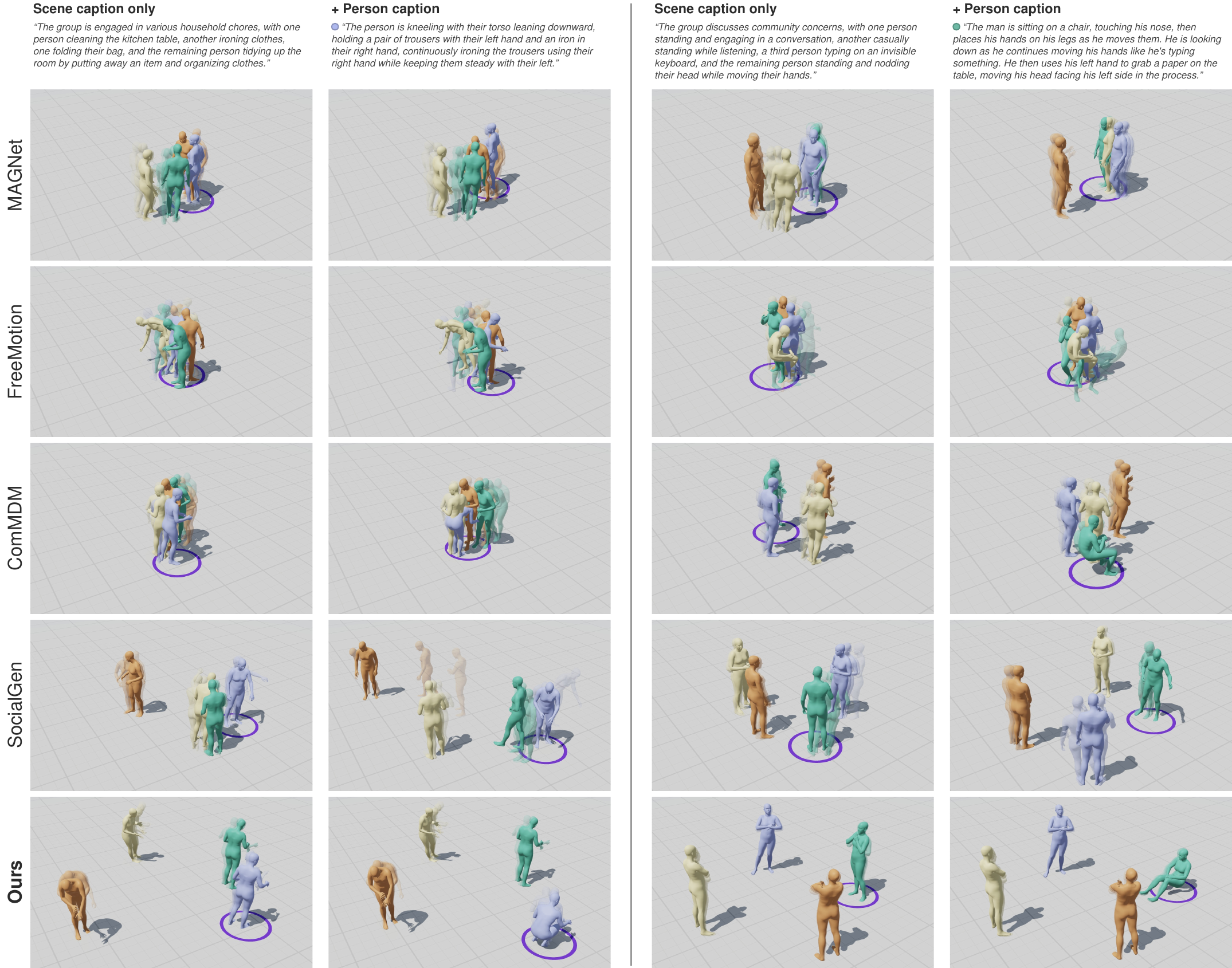}
\vspace{-0.4cm}
\caption{\textbf{Text-to-motion generation with scene and individual captions} from Embody3D test set. Each method is conditioned on the scene caption alone (left column of each example) and with one added person's caption (right column, violet ring) under the same seed. Tiles show the last frame of 10\,s clips with translucent earlier poses.}
\vspace{-0.5cm}
\label{fig:t2m}
\end{figure*}

\section{Evaluation}
\label{sec:evaluation}
We evaluate \method on text-to-motion generation (Sec.~\ref{sec:textresults}), motion forecasting (Sec.~\ref{sec:forecast}), social control and crowd scaling (Sec.~\ref{sec:control}), and ablations (Sec.~\ref{sec:ablation}).

\subsection{Experimental Setup}
\label{sec:evalsetup}
\paragraph{Datasets.}
We train on the Embody3D training set~\cite{mclean2025embody3d}, with additional single-person supervision from HumanML3D training set~\cite{mahmood2019amass,guo2022humanml3d}, and evaluate on the Embody3D test set, following MAGNet's split~\cite{mclean2025embody3d,maluleke2025magnet}. Motions are sampled at 30 fps and divided into 100-frame windows for training (Supp.~\ref{sec:supp_evalsetup}).

\paragraph{Baselines.}
We compare against joint multi-person models MAGNet~\cite{maluleke2025magnet} and SocialGen~\cite{yu2026socialgen}, as well as number-free methods that compose single-person priors, FreeMotion~\cite{freemotion2024} and ComMDM~\cite{shafir2024human}. All are retrained on our training setup with matched data, augmentation, model capacity, and training budget, receiving the same control signals and motion history through their native conditioning (see Supp.~\ref{sec:supp_baselines}). Retrained baselines share the LLM2Vec text encoder~\cite{behnamghader2024llm2vec, meta2024llama3} except SocialGen, which uses its native T5 text encoder~\cite{raffel2020exploring}. MAGNet supports at most four people and is excluded from scaling experiments to larger crowds. In each benchmark, all methods receive only that benchmark's control signals, and no method uses collision guidance except where marked in crowd scaling experiments.

\paragraph{Metrics.}
\emph{Text-to-motion.}
We train person- and scene-level TMR evaluators~\cite{petrovich23tmr} on Embody3D to measure individual motion-caption and group motion-scene alignment, respectively. Both use a frozen T5 encoder~\cite{raffel2020exploring} with a trainable text head and a transformer motion encoder, trained contrastively. Following~\cite{guo2022humanml3d}, we report R@$k$ (32 candidates), multimodal distance (MM), FID, and diversity as mean and standard deviation over 20 generation seeds. To account for potential text encoder bias from SocialGen, we report supplementary results using less discriminative BiGRU evaluators~\cite{guo2022humanml3d} with independent GloVe embeddings, which yield largely consistent method rankings (Supp. Tab.~\ref{tab:supp_t2m_glove}).

\emph{Forecasting.}
We report mean per-joint position error (MPJPE, m), velocity error (MPJVE, m/s), and foot skating (FS, m/s), measured as the horizontal velocity of feet in contact with the floor.

\emph{Social control.}
We report spacing error against commanded distances (m), pairing accuracy (share of person-frames whose nearest neighbor is the commanded partner), leader alignment (cosine between followers' facing and the direction to the leader), and facing contrast, which subtracts alignment toward other followers from alignment toward the leader to measure preference to the leader (Supp.~\ref{sec:supp_metrics}).

\emph{Crowd scaling.}
We report generation efficiency via scene FPS on a single NVIDIA A100, generated crowd radius $r$ (Sec.~\ref{sec:stage1}) and its error against the target radius, and collision rate, measured as the fraction of person-frames with another pelvis within 0.35\,m.

\subsection{Text-to-Motion Generation}
\label{sec:textresults}
We generate each 10\,s test clip from its scene and individual captions in 100-frame windows and evaluate both levels (Table~\ref{tab:text_tmr}). \method achieves the best results on most metrics, including all scene retrieval and multimodal distance metrics. As shown in Fig.~\ref{fig:t2m}, FreeMotion and MAGNet follow individual captions but yield weak scene coherence with heavy overlap between humans. SocialGen achieves the best scene FID but has lower person retrieval, resulting in weaker response to individual caption changes. In contrast, when an individual caption is added, \method{} achieves the target individual action without disrupting the group.

\subsection{Motion Forecasting: Social Consistency}
\label{sec:forecast}
\begin{figure}[t]
\vspace{-0.5cm}
\centering
\includegraphics[width=\linewidth]{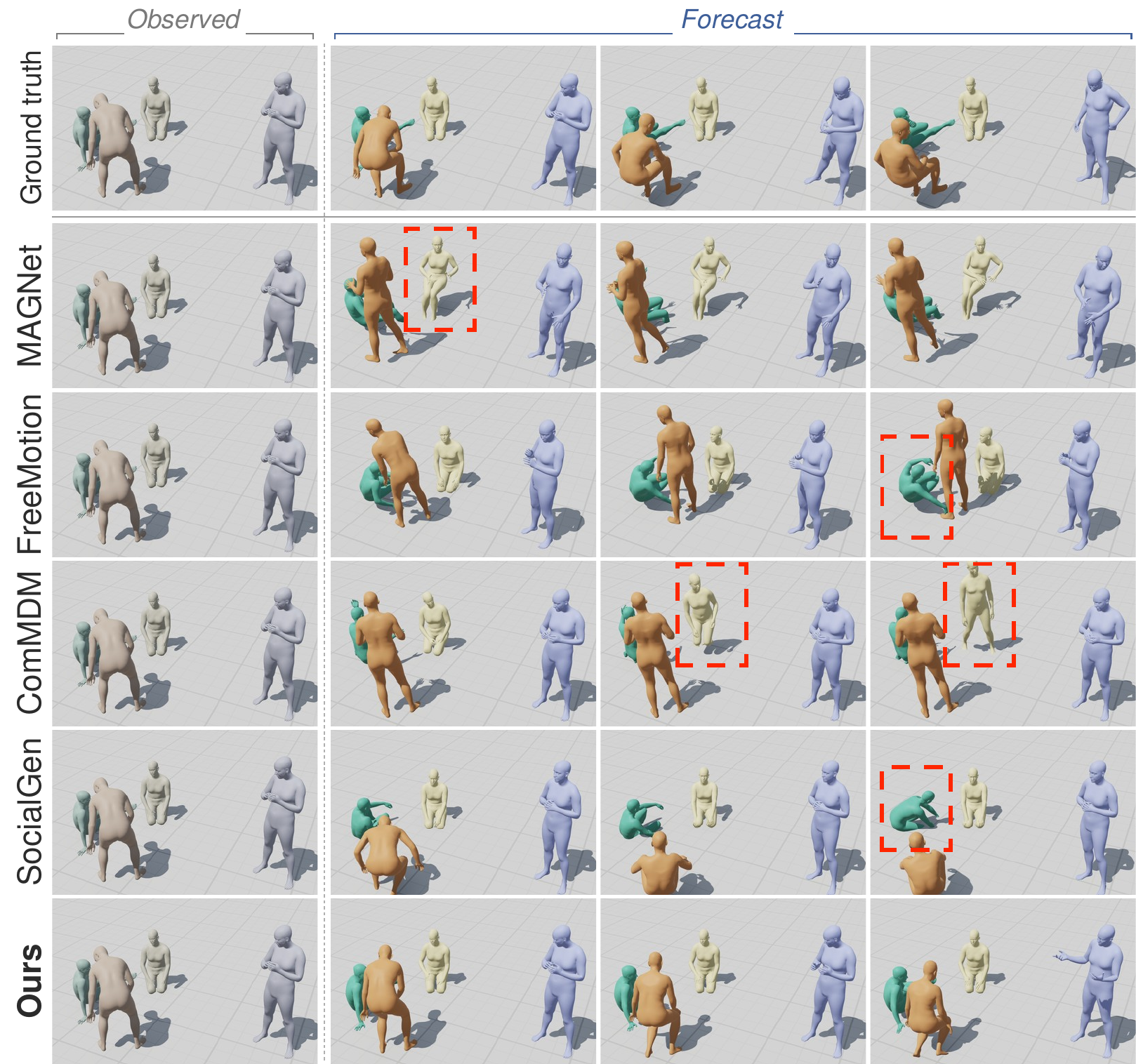}
\vspace{-0.6cm}
\caption{\textbf{Motion forecasting} of a four-person test scene from Embody3D. Rows: ground truth, then each method; columns: one
observed frame (grey) and three forecast frames. All methods continue the same 40-frame history and forecast 100 future frames.}
\label{fig:forecast}
\end{figure}

We forecast 100 or 300 future frames starting from a 40-frame ground-truth history, using the rollout setup in Sec.~\ref{sec:rollout}. Following MAGNet~\cite{maluleke2025magnet}, we evaluate one window from the start of every multi-person test sequence, and average metrics over ten samples per sequence. As shown in Table~\ref{tab:forecast}, \method achieves the lowest MPJPE, MPJVE, and foot skating at both lengths. Figure~\ref{fig:forecast} shows that, unlike baselines exhibiting abrupt or unnatural motion transitions, \method maintains coherent individual motion and social interactions.

\begin{table}[t]
\centering
\scriptsize
\setlength{\tabcolsep}{2.4pt}
\resizebox{\columnwidth}{!}{%
\begin{tabular}{@{}l*{6}{c}@{}}
\toprule
& \multicolumn{3}{c}{$100$ frames ($3.3$\,s)} & \multicolumn{3}{c}{$300$ frames ($10$\,s)} \\
\cmidrule(lr){2-4}\cmidrule(l){5-7}
Method & MPJPE (m)$\downarrow$ & MPJVE (m/s)$\downarrow$ & FS (m/s)$\downarrow$ & MPJPE (m)$\downarrow$ & MPJVE (m/s)$\downarrow$ & FS (m/s)$\downarrow$ \\
\midrule
MAGNet~\cite{maluleke2025magnet} & 0.284 & 0.298 & 0.300 & 0.491 & 0.327 & 0.276 \\
FreeMotion~\cite{freemotion2024} & 0.530 & 0.333 & 0.267 & 0.798 & 0.332 & 0.282 \\
ComMDM~\cite{shafir2024human} & \underline{0.232} & \underline{0.234} & \underline{0.151} & \underline{0.416} & \underline{0.217} & \underline{0.141} \\
SocialGen~\cite{yu2026socialgen} & 0.248 & 0.251 & 0.170 & 0.517 & 0.284 & 0.194 \\
\midrule
\method & \textbf{0.190} & \textbf{0.163} & \textbf{0.128} & \textbf{0.341} & \textbf{0.156} & \textbf{0.141} \\
\bottomrule
\end{tabular}%
}
\vspace{-0.3cm}
\caption{Motion forecasting on Embody3D test set from a 40-frame history (348 test sequences, ten samples each). Best and second-best results are bold and underlined.}
\label{tab:forecast}
\end{table}

\begin{table}[t]
\vspace{-0.2cm}
\centering
\scriptsize
\setlength{\tabcolsep}{3.2pt}
\begin{tabular}{@{}lccccc@{}}
\toprule
Method & Spacing (m)$\downarrow$ & Pair (\%)$\uparrow$ & Leader$\uparrow$ & Facing$\uparrow$ & FS (m/s)$\downarrow$ \\
\midrule
MAGNet~\cite{maluleke2025magnet} & 0.85 & 23.4 & 0.52 & 0.00 & 0.414 \\
FreeMotion~\cite{freemotion2024} & 0.92 & 29.0 & 0.23 & 0.07 & 0.246 \\
ComMDM~\cite{shafir2024human} & \underline{0.56} & \underline{37.2} & 0.33 & 0.03 & \underline{0.102} \\
SocialGen~\cite{yu2026socialgen} & 0.76 & 31.8 & \underline{0.75} & \underline{0.17} & 0.130 \\
\midrule
\method & \textbf{0.30} & \textbf{75.0} & \textbf{0.95} & \textbf{0.24} & \textbf{0.097} \\
\bottomrule
\end{tabular}
\vspace{-0.3cm}
\caption{Social control on Embody3D test set (16 scenes per command). Best and second-best results are bold and underlined.}
\vspace{-0.6cm}
\label{tab:control}
\end{table}

\begin{figure}[!htbp]
\vspace{-0.3cm}
\centering
\includegraphics[width=\linewidth]{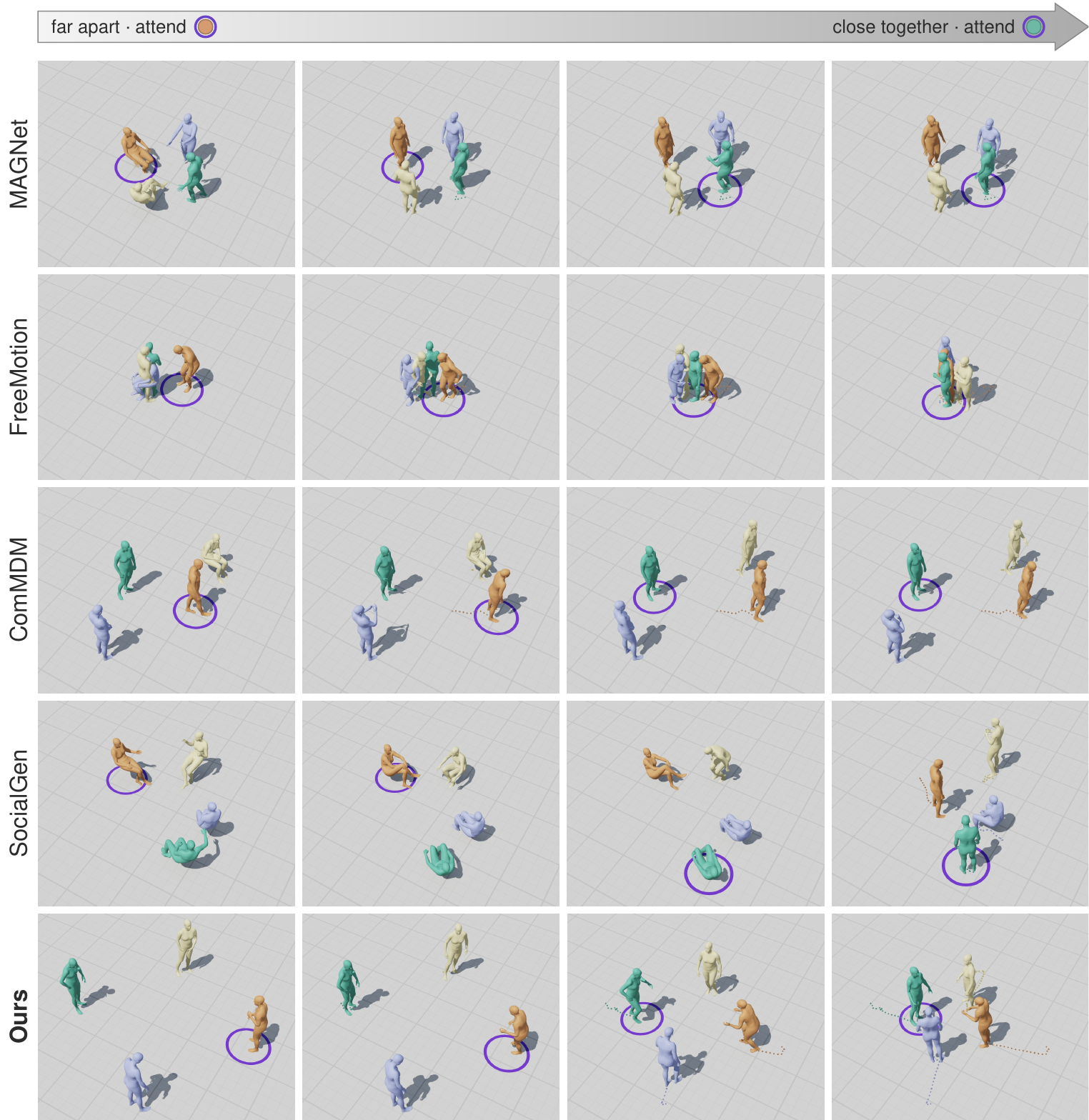}
\vspace{-0.6cm}
\caption{\textbf{Social control.} The command switches from far apart (3\,m) with everyone attending one leader to close
together (1.2\,m) attending another leader (gradient bar). The leader is marked with a violet ring, dotted lines
trace each person's ground trajectory.}
\vspace{-0.6cm}
\label{fig:control}
\end{figure}

\begin{figure*}[t]
\vspace{-0.2cm}
\centering
\includegraphics[width=\linewidth]{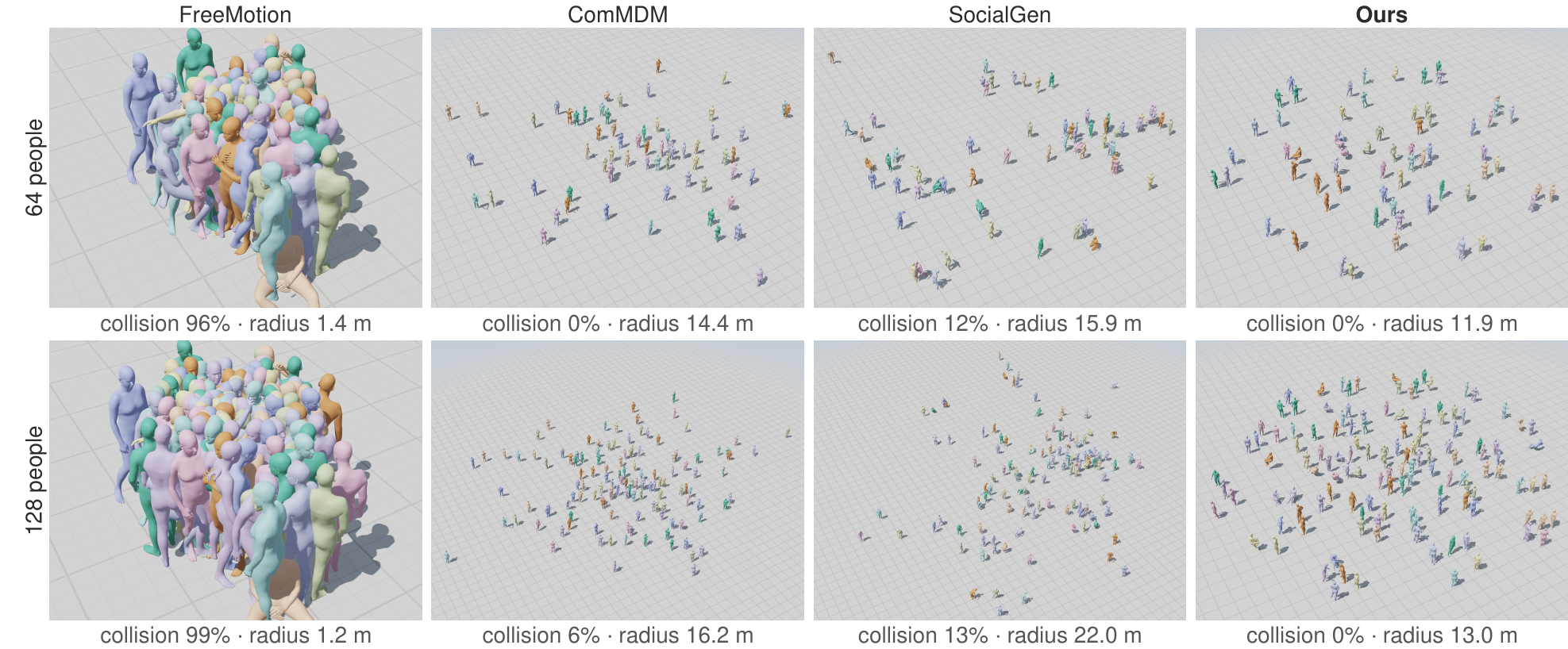}
\vspace{-0.6cm}
\caption{\textbf{Crowd scaling} at 64 (top) and 128 (bottom) people under the same crowd-scale target. FreeMotion piles people up, ComMDM and SocialGen spread beyond the target radius with collision, while \method forms a collision-free crowd closest to the target.}
\vspace{-0.3cm}
\label{fig:scaling}
\end{figure*}

\subsection{Social Control and Extrapolation}
\label{sec:control}
\paragraph{Social control.}
We evaluate text-free generation of four-person scenes over 300 frames under three relational commands, including fixed pairwise spacing, two separated dyads facing their partners, and followers attending a common leader. Each setting includes 16 scenes with randomly assigned roles. As shown in Table~\ref{tab:control}, baselines exhibit limited responsiveness to relational commands, while \method maintains low spacing error, achieves 75.0\% pairing accuracy and 0.95 leader alignment, with the lowest foot skating. The moderate facing contrast arises as followers also face one another near the leader in social settings, reflecting plausible group behavior. Figure~\ref{fig:control} further illustrates \method adapting to changing spacing and leader commands, whereas baselines struggle to achieve the specified interactions.
\vspace{-0.5cm}
\paragraph{Extrapolation to larger groups.}
Captured groups in the Embody3D dataset contain at most four people, resulting in tiled training crowds of at most 32 people (Sec.~\ref{sec:training}). We evaluate crowds of $N\in\{32,64,128\}$, commanding the same crowd scale (10\,m radius) for all methods with the same crowd-scale guidance weight $w_3=1.5$ (Table~\ref{tab:scale_physics}). \method comes closest to the target radius at every $N$ with fewer collisions, which collision guidance further removes entirely. Moreover, \method is 6--23$\times$ faster than baselines. As shown in Fig.~\ref{fig:scaling}, FreeMotion collapses into a dense pile, while ComMDM and SocialGen spread beyond target with collision.

\begin{table}[t]
\centering
\scriptsize
\setlength{\tabcolsep}{2.5pt}
\resizebox{\columnwidth}{!}{%
\begin{tabular}{@{}clcccc@{}}
\toprule
$N$ & Method & FPS $\uparrow$ & Radius (m) & Radius err.\ (m) $\downarrow$ & Collision (\%) $\downarrow$ \\
\midrule
\multirow{5}{*}{32}
 & FreeMotion~\cite{freemotion2024} & 1.3 & 1.2\ci{0.1} & 8.8\ci{0.1} & 88.3\ci{3.3} \\
 & ComMDM~\cite{shafir2024human} & 1.3 & 16.5\ci{2.4} & 6.5\ci{2.4} & 3.2\ci{4.2} \\
& SocialGen~\cite{yu2026socialgen} & 4.3 & 20.7\ci{2.5} & 10.7\ci{2.5} & 39.4\ci{16.5} \\
 & \method{} & \textbf{25.7} & 11.8\ci{0.4} & \textbf{1.8}\ci{0.4} & \underline{0.0}\ci{0.2} \\
 & \quad + collision guidance & \underline{24.4} & 11.8\ci{0.4} & \textbf{1.8}\ci{0.4} & \textbf{0.0}\ci{0.0} \\
\midrule
\multirow{5}{*}{64}
 & FreeMotion~\cite{freemotion2024} & 0.6 & 1.2\ci{0.1} & 8.8\ci{0.1} & 93.8\ci{2.3} \\
 & ComMDM~\cite{shafir2024human} & 0.7 & 17.0\ci{1.4} & 7.0\ci{1.4} & 4.7\ci{5.1} \\
 & SocialGen~\cite{yu2026socialgen} & 1.9 & 19.7\ci{3.0} & 9.7\ci{3.0} & 20.3\ci{9.0} \\
 & \method{} & \textbf{14.0} & 12.4\ci{0.4} & \textbf{2.4}\ci{0.4} & \underline{0.5}\ci{0.9} \\
 & \quad + collision guidance & \underline{13.5} & 12.5\ci{0.3} & \underline{2.5}\ci{0.3} & \textbf{0.0}\ci{0.0} \\
\midrule
\multirow{5}{*}{128}
 & FreeMotion~\cite{freemotion2024} & 0.3 & 1.3\ci{0.1} & 8.7\ci{0.1} & 96.9\ci{0.9} \\
 & ComMDM~\cite{shafir2024human} & 0.3 & 17.2\ci{1.0} & 7.2\ci{1.0} & 8.3\ci{3.0} \\
 & SocialGen~\cite{yu2026socialgen} & 0.9 & 21.6\ci{2.3} & 11.6\ci{2.3} & 13.5\ci{4.6} \\
 & \method{} & \textbf{6.6} & 13.1\ci{0.2} & \textbf{3.1}\ci{0.2} & \underline{3.5}\ci{1.8} \\
 & \quad + collision guidance & \underline{6.5} & 13.2\ci{0.2} & \underline{3.2}\ci{0.2} & \textbf{0.0}\ci{0.0} \\
\bottomrule
\end{tabular}%
}
\vspace{-0.3cm}
\caption{Crowd scaling over 20 scenes of 100 frames. All methods condition on only crowd scale targeting a 10\,m radius with crowd-scale guidance ($w_3=1.5$); + collision guidance: \method additionally with collision guidance.}
\label{tab:scale_physics}
\end{table}

\subsection{Ablation Study}
\label{sec:ablation}
We ablate the social latent and joint training process (Table~\ref{tab:ablation}). Removing social latents degrades motion retrieval and forecasting performance, suggesting that trajectories alone cannot fully specify detailed body motion. Introducing social latents without joint training fails to recover the lost performance, highlighting the importance of aligning global social representations with local motion synthesis.

\providecommand{\cmark}{\checkmark}
\providecommand{\xmark}{$\times$}
\begin{table}[t]
\centering
\footnotesize
\setlength{\tabcolsep}{4pt}
\resizebox{\linewidth}{!}{%
\begin{tabular}{@{}cccccccc@{}}
\toprule
Social & Joint & \multicolumn{4}{c}{Text-to-motion} & \multicolumn{2}{c}{Forecast (100 frames)} \\
\cmidrule(lr){3-6}\cmidrule(l){7-8}
latent & training & P-R@1$\uparrow$ & S-R@1$\uparrow$ & P-FID$\downarrow$ & S-FID$\downarrow$ & MPJPE$\downarrow$ & MPJVE$\downarrow$ \\
\midrule
\xmark & \xmark & 0.151 & 0.212 & 0.225 & 0.227 & 0.213 & 0.167 \\
\cmark & \xmark & 0.148 & 0.221 & 0.247 & \textbf{0.201} & 0.214 & 0.185 \\
\cmark & \cmark & \textbf{0.176} & \textbf{0.229} & \textbf{0.188} & 0.222 & \textbf{0.190} & \textbf{0.163} \\
\bottomrule
\end{tabular}}
\caption{Ablation of the social latent and joint training on text-to-motion and motion forecasting. Best results are bold.}
\vspace{-0.6cm}
\label{tab:ablation}
\end{table}

\section{Conclusion}
\label{sec:conclusion}
We presented \method, a framework for controllable multi-person 3D motion generation that separates global social coordination from local body motion. SocialDiT jointly generates compact trajectories under individual and scene descriptions, relational commands, and crowd scale conditioning, and BodyDiT synthesizes detailed motion for each person from these trajectories and social latents $\mathbf{z}^i_t$ read from hidden states of SocialDiT. Experiments on Embody3D show improved text-to-motion generation, forecasting, and social control over retrained baselines, with efficient generation to large crowds beyond the training distribution.

\paragraph{Limitations and future work.} Our approach models social interactions primarily through spatial relationships and motion, without explicitly accounting for scene geometry or object interactions. Incorporating scene context and physical interaction reasoning is a promising direction toward more realistic, environment-aware multi-person motion generation.


{
    \small
    \bibliographystyle{ieeenat_fullname}
    \bibliography{main}
}
\newpage
\maketitlesupplementary
\appendix

\newsavebox{\suppfitbox}
\newcommand{\fitwidth}[1]{\sbox{\suppfitbox}{#1}\ifdim\wd\suppfitbox>\linewidth\resizebox{\linewidth}{!}{\usebox{\suppfitbox}}\else\usebox{\suppfitbox}\fi}


\section*{Overview}
Sec.~\ref{sec:supp_impl} describes the implementation of \method, including the motion and trajectory representations (Sec.~\ref{sec:supp_repr}), SocialDiT (Sec.~\ref{sec:supp_social}), BodyDiT (Sec.~\ref{sec:supp_body}), joint training (Sec.~\ref{sec:supp_joint}), data and augmentation (Sec.~\ref{sec:supp_data}), and inference with guidance and long-sequence rollout (Sec.~\ref{sec:supp_infer}), with hyperparameters summarized in Tab.~\ref{tab:supp_hparams}. Sec.~\ref{sec:supp_eval} describes the evaluation, including data and group sizes (Sec.~\ref{sec:supp_evalsetup}), the retrained baselines (Sec.~\ref{sec:supp_baselines}), metrics and protocols with text-to-motion results under GloVe/BiGRU evaluators (Sec.~\ref{sec:supp_metrics}), the ablation protocol (Sec.~\ref{sec:supp_ablation}), and additional results on ground-truth trajectories, shorter forecasting histories, and collision guidance settings (Sec.~\ref{sec:supp_more}).

\section{Implementation Details}
\label{sec:supp_impl}

\subsection{Representations}
\label{sec:supp_repr}

\paragraph{Motion state.}
The motion state $\mathbf{m}^i_t\in\mathbb{R}^{447}$ stacks the root translation (3), root rotation (6D), rotations of the 21 body and 30 finger joints (51$\times$6D), and forward-kinematics (FK) positions (m) and velocities (m per frame) of the 22 body joints (2$\times$66). Heights are measured from the floor ($y=0$), which we estimate for each person as the median over frames of their lowest FK joint height, and people in one scene share the lowest of these estimates. Joint positions and velocities are redundant with the rotations; they provide Cartesian structure to the network and are discarded at decoding.

\paragraph{Scene frame.}
The shared scene frame is centered at the frame-0 centroid of the present people's ground positions and rotated so that the first person's frame-0 heading points along $+z$. Because SocialDiT has no person-index embeddings, the choice of reference person only removes a global yaw that no condition specifies. In autoregressive rollout, each window defines its own scene frame at its first history frame.

\paragraph{Trajectory state.}
The trajectory state $\mathbf{x}^i_t\in\mathbb{R}^{23}$ contains the ground position $\mathbf{p}^i_t$ (2), heading $\mathbf{H}^i_t$ (6D), head orientation in the scene frame (6D), and head and wrist positions (3$\times$3). The ground position is the horizontal part of the SMPL-X root translation, and the heading is the yaw of the body's forward axis. The head and wrist positions are expressed in the ground frame $\mathbf{G}^i_t$ as horizontal offsets from the root, rotated into the heading frame, together with floor-relative heights.

\paragraph{BodyDiT state.}
BodyDiT stores the root relative to the ground frame. Its state replaces the root rotation of $\mathbf{m}^i_t$ by the tilt $\tilde{\mathbf{R}}^i_t=(\mathbf{H}^i_t)^\top\mathbf{R}^i_t$ and appends $\mathbf{H}^i_t$ (6D), giving 453 channels, each normalized by dataset statistics. The ground-frame channels (the horizontal root translation and $\mathbf{H}^i_t$) of the initial noise are replaced by the trajectory's values plus Gaussian noise with standard deviation $\sigma\sim\mathcal{U}(0,0.1)$ (normalized units, per sample) during training and $\sigma=0$ at inference. All other channels, including root height and tilt, start from noise. Apart from pinned history frames, no channel is clamped during integration, so BodyDiT's output root is the final root. The root rotation $\mathbf{R}^i_t=\mathbf{H}^i_t\tilde{\mathbf{R}}^i_t$ is composed before the kinematic losses and at decoding.

\subsection{SocialDiT}
\label{sec:supp_social}

\paragraph{Architecture.}
SocialDiT has 16 blocks of width 512 with 8 heads and RMS-normalized queries and keys. Temporal attention uses a fixed sinusoidal absolute temporal embedding added to the input together with temporal RoPE, and social attention uses 2D RoPE on ground positions (wavelengths 0.25--64\,m) and 1.5-entmax with a learned per-head temperature. Each block is modulated by adaptive layer normalization on the flow-time embedding.

\paragraph{Captions.}
Captions are encoded by a frozen LLM2Vec encoder (4096-d), and a per-person caption is represented by its sentence embedding. After every block, it is projected by a zero-initialized linear layer and added to that person's tokens. The scene caption is read by zero-initialized cross-attention over its token states ($\leq$128 tokens, corpus mean subtracted) after every block.

\paragraph{Crowd scale.}
We compute the crowd scale $s=\ln\max(r,0.5\,\mathrm{m})$ (Eq.~\ref{eq:radius}) over the people present after augmentation. Its embedding $[\sin(\pi 2^f s/4),\cos(\pi 2^f s/4)]_{f=0}^{7}$ passes through a zero-initialized MLP and is added to the flow-time embedding. The scale is dropped for 30\% of windows, but never dropped for tiled or rescaled windows, whose extent the scene caption does not describe.

\paragraph{Relational commands in training.}
For each window, we compute $\mathbf{e}^{ij}_t$ for all ordered pairs of present people on all frames. With probability 0.5, the window becomes an endpoint window, in which the proximity channel on every frame is replaced by its value at the last valid frame and $f^{ij}=1$ for all pairs, while gaze and bearing remain per frame. We then sparsify the commands of each source person $i$ by ranking the outgoing pairs by $\bar a^{ij}+0.5\,\bar\rho^{ij}$ (means over the window) plus Gumbel noise at temperature 0.3 and keeping the top $k=\lfloor (n_i+1)^u\rfloor-1$, with $u\sim\mathcal{U}(0,1)$ and $n_i$ the number of available pairs. A kept pair is specified on every frame of the window. All commands of a window are dropped with probability 0.75, and the commands to and from a person whose caption is kept are dropped with probability 0.3, so that the caption must explain their behavior.

\paragraph{Command bias.}
The command bias is $b_\theta(\mathbf{e})=5\tanh\bigl(\mathrm{L}_\ell(\mathbf{e})+\mathrm{MLP}_\ell(\mathbf{e})\bigr)\,e^{g_\ell}$, where $g_\ell$ is a learned per-layer gain initialized to 0, $\mathrm{L}_\ell$ is a zero-initialized linear layer, and $\mathrm{MLP}_\ell$ has 16 SiLU hidden units and a zero-initialized output layer. Both output one value per head, so commands have no effect at initialization, and the bias is applied only where $m^{ij}=1$.

\paragraph{Hand-written commands.}
Users give a desired distance $d$ (converted to $\rho=\exp(-d/1.5\,\mathrm{m})$), gaze alignment, and bearing. Unconstrained pairs are left unspecified ($m^{ij}=0$) or, when groups must stay apart, given a far distance with gaze $0$. The goal flag is constant over the window and is 0 (persistent proximity) in our control benchmark.

\paragraph{Losses.}
$\mathcal{L}_{\mathrm{flow}}^{\mathrm{traj}}$ is the velocity regression of Eq.~\ref{eq:flow}, with the 10 frames after the history weighted $\times3$ when history is present. $\mathcal{L}_{\mathrm{temp}}$ and $\mathcal{L}_{\mathrm{rel}}$ act on the clean estimate $\hat{\mathbf{X}}=\mathbf{X}_\tau+(1-\tau)\,\mathbf{v}_\theta$ and are weighted by $\tau$. $\mathcal{L}_{\mathrm{temp}}$ is an L1 loss on the first and second temporal differences of $\hat{\mathbf{X}}$ against the ground truth with per-group weights (ground position 25, rotations 4, head and wrist positions 1), applied only for $\tau\geq0.8$, and $\mathcal{L}_{\mathrm{rel}}$ ($\lambda_{\mathrm{rel}}=50$) is an L1 loss on pairwise ground distances for pairs within 6\,m. For $\mathcal{L}_{\mathrm{pair}}$ ($\lambda_{\mathrm{pair}}=3$), a lightweight decoder on the concatenated final-layer hidden states of each pair within 6\,m predicts their relative ground transform, namely the distance, the relative position in $\mathbf{G}^i_t$, the cosines between each person's body forward axis and the direction to the other, and the cosine of their heading difference, trained with an MSE loss that is not weighted by $\tau$.

\subsection{BodyDiT}
\label{sec:supp_body}

\paragraph{Architecture and conditioning.}
BodyDiT has 11 blocks of width 1024 with 16 heads. Head orientation and head and wrist positions, re-expressed in the per-frame ground frame $\mathbf{G}^i_t$, are mapped by a zero-initialized linear layer and added to the per-frame input tokens. During pretraining, the pseudo social latent $\mathbf{W}_c(c^i)$, where $\mathbf{W}_c$ maps the 4096-d caption embedding to 128 dimensions, is mapped by a linear layer (128$\to$1024, zero-initialized at the start of pretraining) and added in the same way. The social latent $\mathbf{z}^i_t$ takes its place during joint training and inference.

\paragraph{Kinematic losses.}
All kinematic terms act on the clean estimate $\hat{\mathbf{M}}^i$ and are weighted by $\tau$. The velocity terms (weight 50 each) are L1 losses on frame-to-frame differences of root translation and joint positions and of the 6D joint rotations, and the root acceleration term (weight 20) is a squared error on the second differences of root translation and rotation. The foot sliding term (weight 100) penalizes, on 24 random pairs of consecutive frames, the horizontal displacement of the FK ankle and foot joints wherever the ground-truth joint is in contact, i.e., within 8\,cm of the lowest foot-joint height in the window and slower than 3\,cm per frame. In $\mathcal{L}_{\mathrm{flow}}^{\mathrm{body}}$, the joint-position and joint-velocity channels of the leg joints are weighted $\times3$. All evaluation metrics use FK of the decoded SMPL-X parameters with the same neutral body shape for every method.

\subsection{Joint Training}
\label{sec:supp_joint}

Joint training starts from the pretrained weights of both stages, with the linear layer of $\mathbf{W}_z$ set to zero so that $\mathbf{z}=\mathbf{0}$ initially. In each step, the conditioning trajectory $\mathbf{X}^{c}$ of a scene is, with probability 0.5, a SocialDiT sample obtained without gradient by integrating from $\mathbf{X}^{\mathrm{gt}}$ noised to $\tau_0$, where $\tau_0$ is drawn from the points $\geq0.3$ of the 8-step sway schedule (Sec.~\ref{sec:supp_infer}; one to three Euler steps), with guidance $w=2.5$ against a branch without captions, commands, and crowd scale and with the ground-truth history pinned; otherwise $\mathbf{X}^{c}=\mathbf{X}^{\mathrm{gt}}$. For the latent pass, we draw $\tau_z\sim\mathcal{U}(0.4,0.8)$ and fresh noise $\boldsymbol\epsilon$, form $\mathbf{X}_{\tau_z}=(1-\tau_z)\boldsymbol\epsilon+\tau_z\,\mathbf{X}^{c}$ with clean history frames, and compute $\mathbf{h}=\text{SocialDiT}(\mathbf{X}_{\tau_z},\tau_z)$ under the step's caption and scale dropout and $\mathbf{z}=\mathbf{W}_z(\mathbf{h})$ with gradient. BodyDiT computes its local frame $\mathcal{T}^i$, ground-frame initialization, and head and wrist conditions from $\mathbf{X}^{c}$ as at inference, takes $\mathbf{z}^i$ as its semantic input, and is supervised with the ground-truth body $\mathbf{M}^{i,\mathrm{gt}}$ in its own local frame. With history, both local frames coincide; otherwise, they differ by the generated frame-0 deviation, which BodyDiT learns to absorb. Finally, the time-pooled $\mathbf{z}^i$ and the embedding of the caption $c^i$ are projected to 256 dimensions by learned heads, and a symmetric InfoNCE loss at temperature 0.07 is computed over the people with a kept caption in each GPU's batch.

All parameters are trained. Relative to the base learning rate, the latent pathway ($\mathbf{W}_z$, BodyDiT's latent input layer, and the InfoNCE heads) uses $\times5$, SocialDiT $\times0.3$ except its scene-caption cross-attention ($\times1$), and BodyDiT $\times1$.

\subsection{Data}
\label{sec:supp_data}

\paragraph{AMASS.}
AMASS~\cite{mahmood2019amass} provides SMPL-X neutral fits. We rotate them from $z$-up to $y$-up about the rest pelvis, resample them to 30\,fps (rotations by slerp), pad the shape coefficients, and run the same preprocessing as for Embody3D, so all channels of $\mathbf{m}^i_t$ are available. Captions come from the HumanML3D~\cite{guo2022humanml3d} training annotations. AMASS clips serve as one-person scenes, cropped to one HumanML3D segment and captioned with one of its sentences, and as replacements.

\paragraph{Window sampling.}
Training windows are cropped within one 10\,s annotation chunk and take the captions at their center. The Embody3D~\cite{mclean2025embody3d} locomotion and charades subsets, like AMASS, are used as one-person scenes without scene captions, and AMASS and locomotion are sampled with weight 2.

\paragraph{Augmentation.}
Tiling composes $K\in\{1,2,4,8\}$ scenes with probabilities 0.4, 0.25, 0.2, and 0.15. The first scene keeps its orientation, every other scene is rotated at random, and neighboring tiles are placed 1--6\,m apart; the batch holds $1/K$ as many samples, so the number of person slots per step stays constant. On 50\% of windows, formation rescaling multiplies the initial layout by $\mathcal{U}(0.85,1.6)$ and adds $\mathcal{N}(0,0.15^2)$\,m jitter. Replacement applies to 30\% of multi-person windows and swaps one person, or two with probability 0.3 when $N\geq3$, for an AMASS clip starting at one of its HumanML3D segments. The clip spans the whole window and is moved rigidly to the replaced person's frame-0 position and heading. We try up to six clips, each at four headings starting from the replaced person's, until none comes within 0.4\,m of anyone over the window, and use the HumanML3D caption only if the segment covers at least half the window. After augmentation, commands, pair-decoder targets, and the crowd scale are recomputed from the new geometry, and the scene caption is dropped for tiled windows and windows with a replacement.

\paragraph{Condition dropout.}
\label{sec:supp_dropout}
A window keeps the scene and person captions, only the scene caption, only the person captions, or none with probabilities 0.4, 0.25, 0.25, and 0.1, and each remaining person caption is dropped with probability 0.3. Commands are sparsified and dropped as in Sec.~\ref{sec:supp_social}, and the crowd scale is dropped for 30\% of windows that are neither tiled nor rescaled. A history of 0--40 frames is present in 20\% of windows; it is dropped with probability 0.5 for windows with at least 16 people and for people with a kept caption, and BodyDiT additionally drops each person's history with probability 0.3. BodyDiT drops all of its conditions (ground-frame initialization, head and wrist inputs, and caption or latent) with probability 0.1, head orientation with probability 0.6, head and wrist positions with probability 0.8, and the trajectory (ground-frame initialization with head and wrist inputs) with probability 0.3, where a dropped ground-frame initialization leaves those channels as pure noise.

\subsection{Inference}
\label{sec:supp_infer}

\paragraph{Sampling.}
We use Euler integration on the sway schedule~\cite{chen2025f5} (coefficient $-1$) with 16 steps for SocialDiT and 32 for BodyDiT. SocialDiT uses the nested classifier-free guidance of Sec.~\ref{sec:rollout} over $\mathcal{C}_0=\varnothing\subset\mathcal{C}_1\subset\mathcal{C}_2\subset\mathcal{C}_3$, which add the captions (individual and scene), the relational commands, and the crowd scale in turn. $v_{\mathcal{C}_0}$ drops all three, and every branch keeps the pinned history. A condition that is not given makes its term vanish ($v_{\mathcal{C}_k}=v_{\mathcal{C}_{k-1}}$), so only branches with distinct condition sets are evaluated. BodyDiT uses no guidance.

\paragraph{Collision guidance.}
At each SocialDiT step, we take the ground positions of the clean estimate $\hat{\mathbf{X}}$ and compute a displacement $\Delta$ that makes them collision-free. We run 64 Jacobi iterations that push every pair closer than $d_{\min}=0.9$\,m apart by half the deficit each and set $\Delta$ to zero on history frames. The velocity becomes
\begin{equation}
v\leftarrow v+\gamma\,\Delta/(1-\tau),
\end{equation}
so that the clean estimate moves by $\gamma\Delta$, with $\gamma=1$. Collision guidance is used only in the ``+ collision guidance'' rows of the crowd-scaling benchmark.

\paragraph{Guidance per experiment.}
Tab.~\ref{tab:supp_guides} lists the settings used for each result, with $w_2=1$ throughout. Text-to-motion gives only captions, so guidance reduces to $\hat v=v_{\mathcal{C}_0}+w_1(v_{\mathcal{C}_1}-v_{\mathcal{C}_0})$. Crowd scaling gives only the crowd scale, so guidance reduces to $\hat v=v_{\mathcal{C}_0}+w_3(v_{\mathcal{C}_3}-v_{\mathcal{C}_0})$, which doubles the SocialDiT evaluations per step. Forecasting and social control use a single conditional evaluation, and collision guidance is off for every other benchmark. Baselines sample with the settings in Tab.~\ref{tab:supp_baselines} and use no collision guidance.

\begin{table*}[t]
\centering
\small
\caption{Guidance settings of \method per experiment. $w_1$ and $w_3$ weight the nested classifier-free guidance on captions and crowd scale ($w_2=1$), and $\gamma$, $d_{\min}$, and the number of iterations configure collision guidance. A dash indicates that the condition is not given or the guidance is off.}
\label{tab:supp_guides}
\fitwidth{%
\begin{tabular}{@{}lcccc@{}}
\toprule
Experiment & $w_1$ & $w_3$ & $\gamma$ & $d_{\min}$ / iterations \\
\midrule
Text-to-motion (Tab.~\ref{tab:text_tmr}) & 2.5 & -- & -- & -- \\
Forecasting (Tab.~\ref{tab:forecast}) & -- & -- & -- & -- \\
Social control (Tab.~\ref{tab:control}) & -- & -- & -- & -- \\
Crowd scaling (Tab.~\ref{tab:scale_physics}) & -- & 1.5 & -- & -- \\
\quad + collision guidance & -- & 1.5 & 1.0 & 0.9\,m / 64 \\
\bottomrule
\end{tabular}}
\end{table*}

\paragraph{Long sequences.}
Windows are 100 frames. Each new window takes 40 history frames from the previous window, ending 20 frames before its end, and generates 60 frames, 20 overlapping and 40 new. History frames count toward the window and are kept as a clean, fixed prefix at every integration step in both stages. SocialDiT receives the previous trajectory and BodyDiT the previous body motion, each re-expressed in the new window's scene frame and the person's local frame. Social latents are read on each window's trajectory with clean history frames, and the 20 overlapping frames are cross-faded with raised-cosine weights. Training samples history lengths from 0 to 40 frames, so shorter observations are supported. The forecasting benchmark observes 40 ground-truth frames, which form the first window's history.

\section{Evaluation Details}
\label{sec:supp_eval}

\subsection{Data and Group Sizes}
\label{sec:supp_evalsetup}
We use MAGNet's Embody3D split~\cite{maluleke2025magnet} with 6,115, 1,400, and 1,636 training, validation, and test sequences. Per-person captions are the Embody3D annotations of movement, action, and posture (three annotators each, per 10\,s chunk), available for the acting and daylife subsets. Scene captions are window-level descriptions generated by Llama-3-8B-Instruct from each capture's scene description and its participants' chunk annotations, filtered to 15--60 words with no person identifiers. Text-to-motion is evaluated on 10\,s (300-frame) acting and daylife test clips aligned with the annotation chunks. Every method generates them in 100-frame windows, with 40 history frames from the previous generated window, and the evaluators read 196 frames at 20\,fps.

Captured Embody3D scenes contain one to four people. Tiling (Sec.~\ref{sec:supp_data}) composes up to eight scenes, so SocialDiT sees crowds of up to 32 people, but each crowd consists of independent captured groups of at most four, and no captured interaction involves more than four people. In Tab.~\ref{tab:scale_physics}, $N=32$ thus matches the largest training crowd, $N=64$ and $128$ exceed it, and all three exceed the largest captured group.

\subsection{Baselines}
\label{sec:supp_baselines}
All baselines are retrained from their released code (SocialGen~\cite{yu2026socialgen}, which has no released code, is reproduced on MotionGPT's~\cite{jiang2023motiongpt} code) on the same training stream as \method, with the same Embody3D split, AMASS/HumanML3D single-person windows, tiling, replacement, caption, command, crowd scale, and history dropout, 100-frame windows at 30\,fps, and the neutral SMPL-X body. One exception is MAGNet which has four person slots and is trained without tiling. All baselines output SMPL-X bodies that are scored by the same evaluation code. Architectures are unchanged apart from the condition inputs and model size (Tab.~\ref{tab:supp_baselines}). Each baseline receives the same per-person and scene captions (LLM2Vec vectors, or raw strings for SocialGen's T5) and the same relational commands $(\mathbf{e}^{ij}_t,m^{ij})$ with \method's sparsification and dropout, attached where the baseline takes conditions (Tab.~\ref{tab:supp_baselines}). For crowd scaling, FreeMotion, ComMDM, and SocialGen sample with the same crowd-scale guidance as \method ($w_3=1.5$).

\paragraph{MAGNet~\cite{maluleke2025magnet}.} MAGNet is a diffusion-forcing transformer over VQ-VAE motion latents (one token per person and 4 frames, four person slots, $x_0$ prediction), which we scale from 6 layers of width 512 to 24 layers of width 1024. Captions and relational commands enter as zero-initialized MLP embeddings added to each person's tokens (the scene caption to all tokens). History enters natively as clean context tokens.

\paragraph{FreeMotion~\cite{freemotion2024}.} A single-person diffusion transformer ($x_0$ prediction, released size of 8 layers and width 1024) generates the first person, and a ControlNet-style interaction module, a trainable copy whose features enter the frozen generator through zero-initialized linear layers, generates each further person conditioned on up to seven already generated people. The summed person and scene LLM2Vec vectors replace its CLIP text feature, and relational commands enter the person tokens of the interaction branch through zero-initialized linear layers. Its released model has no history input, so in Tab.~\ref{tab:forecast} the history frames replace the $x_0$ prediction at every sampling step.

\paragraph{ComMDM~\cite{shafir2024human}.} Per-person MDM denoisers ($x_0$ prediction, scaled to 24 layers of width 1024) are coupled by a trainable communication block on the frozen MDM, which also predicts each person's initial placement. The person and scene LLM2Vec vectors enter MDM's condition token, and the block attends over all other people, with relational commands entering it as zero-initialized embeddings. As released, it is trained on two people per scene, and history frames are imposed by MDM's inpainting.

\paragraph{SocialGen~\cite{yu2026socialgen}.} As no code is released, we reproduce SocialGen on MotionGPT's released VQ-VAE and flan-T5-base motion-language model, with its per-person relative-placement tokens and its text-to-motion, prediction, and reaction tasks. Captions enter as raw strings in the T5 instruction, and relational commands as a zero-initialized embedding added to the decoder inputs. History enters through the prediction task as the given placement and first 10 motion tokens of each observed person. For crowd scaling, generation is chained, and further people are generated one at a time, conditioned on already generated people.

\begin{table*}[t]
\centering
\small
\caption{Parameter counts and how each method receives relational commands, generates large groups, and samples. Parameter counts include all parameters trained on our data, excluding the frozen LLM2Vec encoder and including the VQ-VAE tokenizers (MAGNet and SocialGen, 19\,M each) and the frozen first-stage networks of FreeMotion (158\,M) and ComMDM (314\,M); the crowd-scale embeddings add at most 1.1\,M.}
\label{tab:supp_baselines}
\fitwidth{%
\begin{tabular}{@{}lr>{\raggedright\arraybackslash}p{0.24\textwidth}>{\raggedright\arraybackslash}p{0.21\textwidth}>{\raggedright\arraybackslash}p{0.26\textwidth}@{}}
\toprule
Method & Params & Relational commands & Large groups & Sampling \\
\midrule
MAGNet & 338\,M & added edge-conditioning module & -- (4 slots) & 50 DDIM steps, $\eta=1$, CFG 2.5, smoothing and foot-skating guidance \\
FreeMotion & 325\,M & zero-init linear inputs to the interaction branch & sequential per person & 50 DDIM steps, CFG 3.5 \\
ComMDM & 333\,M & zero-init embeddings in the communication block & pairwise, chained & 50 ancestral steps, CFG 2.5 \\
SocialGen & 245\,M & zero-init embedding added to decoder positions & jointly up to 32; beyond, one person at a time autoregressively & top-$k$ 50 sampling, no text CFG; crowd-scale guidance on logits \\
\method & 328\,M & social-attention bias (Eq.~\ref{eq:socialattention}) & joint & Tab.~\ref{tab:supp_guides} \\
\bottomrule
\end{tabular}}
\end{table*}

\subsection{Metrics}
\label{sec:supp_metrics}

\paragraph{Text-to-motion.}
The person and scene TMR evaluators are trained on the training split, selected on the validation split, and applied to the test split, so no evaluated caption or motion is seen in training. Retrieval uses batches of 32 candidates. Each method generates the test set with 20 seeds, and tables report the mean and the standard deviation over seeds ($\pm$). The evaluators use a frozen T5 text encoder, and SocialGen's language model is built on T5, so they share a text backbone. As a check with an independent text encoder, Tab.~\ref{tab:supp_t2m_glove} scores the same samples with GloVe/BiGRU evaluators following the T2M recipe~\cite{guo2022humanml3d}, trained on the same split. Under both evaluators, \method is best on scene retrieval, scene MM, person MM, and person FID, and FreeMotion leads person R@1 (and person R@2--3 under GloVe). Among scene-level metrics, only the scene-FID leader changes. SocialGen leads under the T5-based evaluator (0.204 vs.\ 0.222 for \method), whereas \method leads under GloVe (2.245 vs.\ 7.667 for SocialGen).

\begin{table*}[t]
\centering
\scriptsize
\setlength{\tabcolsep}{2.2pt}
\fitwidth{%
\begin{tabular}{@{}l*{12}{c}@{}}
\toprule
& \multicolumn{6}{c}{Person (GloVe/BiGRU)} & \multicolumn{6}{c}{Scene (GloVe/BiGRU)} \\
\cmidrule(lr){2-7}\cmidrule(l){8-13}
Method & $\Rone\uparrow$ & $\Rtwo\uparrow$ & $\Rthree\uparrow$ & $\mathrm{MM}\downarrow$ & $\mathrm{FID}\downarrow$ & $\mathrm{Div.}\rightarrow$ & $\Rone\uparrow$ & $\Rtwo\uparrow$ & $\Rthree\uparrow$ & $\mathrm{MM}\downarrow$ & $\mathrm{FID}\downarrow$ & $\mathrm{Div.}\rightarrow$ \\
\midrule
Ground Truth & 0.255 & 0.417 & 0.537 & 4.075 & 0.193 & 7.294 & 0.212 & 0.368 & 0.487 & 4.472 & 0.236 & 8.743 \\
\midrule
MAGNet~\cite{maluleke2025magnet} & 0.151\ci{.004} & 0.268\ci{.006} & 0.365\ci{.006} & 5.167\ci{.018} & 5.047\ci{.106} & 6.568\ci{.088} & 0.122\ci{.005} & 0.205\ci{.006} & 0.266\ci{.007} & 10.582\ci{.085} & 77.239\ci{2.050} & 11.220\ci{.182} \\
FreeMotion~\cite{freemotion2024} & \textbf{0.173}\ci{.004} & \textbf{0.292}\ci{.005} & \textbf{0.386}\ci{.005} & 5.240\ci{.033} & 7.300\ci{.154} & 6.375\ci{.089} & 0.121\ci{.004} & 0.209\ci{.005} & 0.278\ci{.006} & 10.760\ci{.089} & 79.264\ci{1.603} & \underline{9.806}\ci{.139} \\
ComMDM~\cite{shafir2024human} & 0.141\ci{.004} & 0.262\ci{.005} & 0.366\ci{.005} & \underline{5.030}\ci{.030} & \underline{3.540}\ci{.096} & \textbf{7.181}\ci{.099} & 0.179\ci{.008} & 0.305\ci{.009} & 0.403\ci{.009} & 6.891\ci{.090} & 20.647\ci{1.199} & 11.614\ci{.181} \\
SocialGen~\cite{yu2026socialgen} & 0.148\ci{.004} & 0.262\ci{.005} & 0.357\ci{.006} & 5.291\ci{.035} & 4.211\ci{.159} & 6.610\ci{.116} & \underline{0.182}\ci{.009} & \underline{0.319}\ci{.011} & \underline{0.431}\ci{.012} & \underline{5.020}\ci{.058} & \underline{7.667}\ci{.322} & 7.410\ci{.093} \\
\midrule
\method & \underline{0.155}\ci{.004} & \underline{0.281}\ci{.005} & \underline{0.386}\ci{.005} & \textbf{5.023}\ci{.028} & \textbf{1.774}\ci{.069} & \underline{7.584}\ci{.075} & \textbf{0.204}\ci{.008} & \textbf{0.358}\ci{.009} & \textbf{0.478}\ci{.010} & \textbf{4.568}\ci{.056} & \textbf{2.245}\ci{.136} & \textbf{9.110}\ci{.099} \\
\bottomrule
\end{tabular}%
}
\caption{Text-to-motion generation on Embody3D scored with GloVe/BiGRU evaluators following the T2M recipe~\cite{guo2022humanml3d}, trained on the same split, whose text encoder is independent of SocialGen's T5 (same samples as Tab.~\ref{tab:text_tmr}, mean $\pm$ standard deviation over 20 seeds). Best and second-best results are bold and underlined.}
\label{tab:supp_t2m_glove}
\end{table*}

\paragraph{Forecasting.}
Every model continues the first 40 ground-truth frames of all people in each of the 348 Embody3D test sequences with two to four people, starting at the sequence's first frame, without text, commands, or guidance. Forecasts of 100 and 300 frames are separate 140- and 340-frame runs, because a longer rollout re-blends the end of a shorter one, and each sequence is forecast with 10 samples. Metrics are computed over the forecast frames on world-frame FK joints (the 21 body joints after the pelvis), and MPJPE and MPJVE are averaged over samples. Foot skating is the mean horizontal speed of the feet on contact frames sliding faster than 0.05\,m/s, where contact means a foot joint within 2\,cm of the floor (the 2nd percentile of the ground-truth foot heights in the window).

\paragraph{Social control.}
Each scene has four people and lasts 300 frames, generated in 100-frame windows without text. Commands specify the relations for the whole sequence, with the bearing channels $(\cos\beta,\sin\beta)$ set to $(a,0)$, with the cosine channel matching the gaze value $a$, and the roles are permuted at random per scene (the same permutation for all methods), so that a bias toward particular person indices cannot score. All metrics use FK joints of the generated bodies, and body orientation $\mathbf{o}$ is computed from the shoulders and hips. For spacing, every pair is commanded to 1.5\,m with gaze 0.8, and the error is the mean $|d^{ij}_t-1.5\,\mathrm{m}|$ of pelvis distances. For pairing, the four people form two dyads whose partners are commanded to 1.5\,m with gaze 0.95, with all other pairs commanded to 2.55\,m with gaze 0, and Pair is the share of person-frames whose nearest person is the commanded partner (chance 33\%). In the leader setting, all followers are commanded to face one leader (gaze 0.95), the leader to loosely face the followers (gaze 0.35), and follower pairs to 2.6\,m with gaze 0. Leader alignment is $\mathrm{Leader}=\frac{1}{|F|}\sum_{f\in F}\cos(\mathbf{o}^f_t,\mathbf{u}^{f\ell}_t)$, averaged over frames, where $F$ is the set of followers, $\ell$ the leader, and $\mathbf{u}^{f\ell}_t$ the direction from follower $f$ to the leader, and the facing contrast $\mathrm{Facing}=\mathrm{Leader}-\frac{1}{|F|}\sum_{f\in F}\frac{1}{|F|-1}\sum_{g\in F\setminus f}\cos(\mathbf{o}^f_t,\mathbf{u}^{fg}_t)$ is zero for a model that faces everyone or no one. FS is computed as in forecasting, with the floor taken from each generated scene's own foot heights.

\paragraph{Crowd scaling.}
For each scene, we sample a reference layout of $N$ people in a 10\,m-radius disc. No relational commands are given, and the layout only sets the crowd-scale target $s$ (Eq.~\ref{eq:radius}) for every method that takes the crowd scale. We report the realized radius $r$, its per-scene error $|r-10\,\mathrm{m}|$, and the collision rate (share of person-frames with another pelvis within 0.35\,m) over 20 scenes per $N$. 

\paragraph{Speed.}
FPS is the number of generated scene frames per wall-clock second for one 100-frame scene on one A100, from conditions to SMPL-X bodies, excluding model loading. For \method, it covers SocialDiT sampling, the latent pass, and BodyDiT for all people, with the step counts and guidance of Tab.~\ref{tab:supp_guides}. Crowd-scale guidance doubles the SocialDiT evaluations per step, and collision guidance adds its Jacobi iterations at each step, which explains the lower FPS of the ``+ collision guidance'' rows. Baselines use the settings of Tab.~\ref{tab:supp_baselines}.

\subsection{Ablation Protocol}
\label{sec:supp_ablation}
Both variants use the two separately pretrained stages. \emph{Without social latent} connects them by the trajectory alone, with BodyDiT receiving no latent input. \emph{Without joint training} reads the social latent $\mathbf{z}^i_t=\mathbf{W}_z(\mathbf{h}^i_t)$ as in the full model and feeds it to BodyDiT in place of the pseudo latent $\mathbf{W}_c(c^i)$, through the same linear layer that maps the pseudo latent during pretraining (Sec.~\ref{sec:supp_body}).
Ablations use the protocols of Tabs.~\ref{tab:text_tmr} and~\ref{tab:forecast}. Text-to-motion averages 20 seeds  and forecasting reports MPJPE and MPJVE at 100 frames.

\begin{table*}[t]
\centering
\small
\caption{Training hyperparameters. Batch sizes count training windows (scenes) per step. The model has 328\,M parameters in total, including the latent and InfoNCE heads. $\lambda_{\mathrm{temp}}$ is folded into the per-group weights of Sec.~\ref{sec:supp_social}, and losses, condition dropout, and sampling are specified in Secs.~\ref{sec:supp_social}--\ref{sec:supp_infer}.}
\label{tab:supp_hparams}
\fitwidth{%
\begin{tabular}{@{}l>{\raggedright\arraybackslash}p{0.74\textwidth}@{}}
\toprule
SocialDiT & 16 blocks, width 512, 8 heads $\times$ 64, FFN $\times$2, dropout 0.1, 160\,M parameters\\
BodyDiT & 11 blocks, width 1024, 16 heads $\times$ 64, FFN $\times$2, dropout 0.1, 167\,M parameters\\
\midrule
\multicolumn{2}{@{}>{\raggedright\arraybackslash}p{0.95\textwidth}@{}}{\textit{Optimization} (AdamW, $\beta=(0.9,0.999)$, weight decay 0.01, bf16, grad.\ clip 1.0, EMA 0.999, cosine to 5\%)}\\
SocialDiT pretraining & 50k steps, batch 1024, lr $2.8\!\times\!10^{-4}$, warmup 1k\\
BodyDiT pretraining & 25k steps, batch 2048, lr $6\!\times\!10^{-4}$, warmup 1k\\
Joint training & 10k steps, batch 1024, lr $1.4\!\times\!10^{-4}$, warmup 250\\
Loss weights & $\lambda_{\mathrm{rel}}=50$, $\lambda_{\mathrm{pair}}=3$, $\lambda_{\mathrm{NCE}}=0.1$, and $\mathcal{L}_{\mathrm{kin}}$ velocity 50, root acceleration 20, foot sliding 100\\
\bottomrule
\end{tabular}}
\end{table*}

\subsection{Additional Results}
\label{sec:supp_more}

\paragraph{Ground-truth trajectories.}
To separate the two stages, we skip SocialDiT sampling and give BodyDiT the ground-truth trajectories, including head and wrist positions, and read the social latents from these trajectories as in Sec.~\ref{sec:stage2}. Tab.~\ref{tab:supp_oracle} compares it with the full model over the same 20 text-to-motion seeds. Ground-truth trajectories raise person R@1 from 0.176 to 0.270 and lower person FID from 0.188 to 0.118, closing about 43\% of the person R@1 gap to ground-truth motion, while scene R@1 is nearly unchanged (0.229 vs.\ 0.231) and scene FID improves from 0.222 to 0.131. Scene retrieval thus depends little on whether the trajectories are generated or captured, and a substantial part of the remaining person-level gap lies in the precision of trajectories.

\begin{table*}[t]
\centering
\small
\caption{Text-to-motion with generated vs.\ ground-truth trajectories (TMR evaluators, mean $\pm$ standard deviation over 20 seeds; Ground Truth and \method as in Tab.~\ref{tab:text_tmr}).}
\label{tab:supp_oracle}
\fitwidth{%
\begin{tabular}{@{}l*{8}{c}@{}}
\toprule
& \multicolumn{4}{c}{Person} & \multicolumn{4}{c}{Scene} \\
\cmidrule(lr){2-5}\cmidrule(l){6-9}
Method & $\Rone\uparrow$ & $\Rthree\uparrow$ & $\mathrm{MM}\downarrow$ & $\mathrm{FID}\downarrow$ & $\Rone\uparrow$ & $\Rthree\uparrow$ & $\mathrm{MM}\downarrow$ & $\mathrm{FID}\downarrow$ \\
\midrule
Ground Truth & 0.396 & 0.691 & 1.067 & 0.043 & 0.271 & 0.570 & 0.940 & 0.019 \\
\midrule
\method & 0.176\ci{.005} & 0.414\ci{.005} & 1.196\ci{.002} & 0.188\ci{.002} & 0.229\ci{.008} & 0.523\ci{.010} & 1.013\ci{.005} & 0.222\ci{.008} \\
\method, ground-truth trajectories & 0.270\ci{.003} & 0.539\ci{.004} & 1.141\ci{.002} & 0.118\ci{.002} & 0.231\ci{.004} & 0.521\ci{.007} & 0.991\ci{.003} & 0.131\ci{.002} \\
\bottomrule
\end{tabular}}
\end{table*}

\paragraph{Shorter history.}
Training samples history lengths from 0 to 40 frames (Sec.~\ref{sec:supp_infer}). Tab.~\ref{tab:supp_hist10} forecasts 100 frames from a 10-frame ground-truth history, otherwise following the protocol of Tab.~\ref{tab:forecast}. \method's MPJPE rises from 0.190 to 0.196\,m, and it remains best on all metrics. MAGNet requires at least 16 context frames and is omitted, and SocialGen's tokenizer observes the first 8 of the 10 frames (two motion tokens).

\begin{table*}[t]
\centering
\small
\caption{Motion forecasting of 100 frames from a 10-frame vs.\ 40-frame history (348 test sequences, ten samples each; 40 frames as in Tab.~\ref{tab:forecast}). Best and second-best results are bold and underlined.}
\label{tab:supp_hist10}
\fitwidth{%
\begin{tabular}{@{}lcccccc@{}}
\toprule
& \multicolumn{3}{c}{10-frame history} & \multicolumn{3}{c}{40-frame history} \\
\cmidrule(lr){2-4}\cmidrule(l){5-7}
Method & MPJPE (m)$\downarrow$ & MPJVE (m/s)$\downarrow$ & FS (m/s)$\downarrow$ & MPJPE (m)$\downarrow$ & MPJVE (m/s)$\downarrow$ & FS (m/s)$\downarrow$ \\
\midrule
MAGNet~\cite{maluleke2025magnet} & \notapp & \notapp & \notapp & 0.284 & 0.298 & 0.300 \\
FreeMotion~\cite{freemotion2024} & 0.781 & 0.333 & 0.265 & 0.530 & 0.333 & 0.267 \\
ComMDM~\cite{shafir2024human} & 0.290 & 0.242 & 0.154 & \underline{0.232} & \underline{0.234} & \underline{0.151} \\
SocialGen~\cite{yu2026socialgen} & \underline{0.262} & \underline{0.228} & \underline{0.145} & 0.248 & 0.251 & 0.170 \\
\midrule
\method & \textbf{0.196} & \textbf{0.168} & \textbf{0.131} & \textbf{0.190} & \textbf{0.163} & \textbf{0.128} \\
\bottomrule
\end{tabular}}
\end{table*}

\paragraph{Collision guidance settings.}
Tab.~\ref{tab:supp_coll} varies the minimum distance $d_{\min}$ and the number of Jacobi iterations of collision guidance in the crowd-scaling benchmark ($w_3=1.5$). Guidance acts on SocialDiT's clean estimates, while collisions are measured on the final bodies, so a margin above the 0.35\,m threshold is needed. With $d_{\min}=0.7$\,m, 0.13--0.14\% of person-frames still collide at $N=128$, and more iterations do not remove them. $d_{\min}=0.8$\,m leaves 0.03\%, and $d_{\min}=0.9$\,m, the setting we use, removes all collisions. A larger $d_{\min}$ widens the crowd slightly (at most 0.2\,m at $N=128$).

\begin{table*}[t]
\centering
\small
\caption{Collision guidance settings in crowd scaling (20 scenes per $N$, crowd-scale guidance $w_3=1.5$ unless noted). FPS is measured on one A100 in separate runs, so differences of a few percent reflect timing variation. The bold row is the setting used in Tab.~\ref{tab:scale_physics}.}
\label{tab:supp_coll}
\fitwidth{%
\begin{tabular}{@{}lc*{9}{c}@{}}
\toprule
& & \multicolumn{3}{c}{$N=32$} & \multicolumn{3}{c}{$N=64$} & \multicolumn{3}{c}{$N=128$} \\
\cmidrule(lr){3-5}\cmidrule(lr){6-8}\cmidrule(l){9-11}
$d_{\min}$ & Iter. & FPS & $r$ (m) & Coll.\,(\%) & FPS & $r$ (m) & Coll.\,(\%) & FPS & $r$ (m) & Coll.\,(\%) \\
\midrule
\multicolumn{2}{@{}l}{no crowd scale, no guidance} & 36.0 & 3.0 & 15.47 & 19.4 & 3.1 & 40.67 & 9.5 & 3.1 & 72.88 \\
\multicolumn{2}{@{}l}{no collision guidance} & 25.7 & 11.8 & 0.04 & 14.0 & 12.4 & 0.45 & 6.6 & 13.1 & 3.52 \\
\midrule
0.7\,m & 64 & 24.4 & 11.8 & 0.00 & 13.1 & 12.4 & 0.00 & 6.3 & 13.1 & 0.13 \\
0.7\,m & 128 & 24.3 & 11.8 & 0.00 & 13.0 & 12.4 & 0.00 & 6.4 & 13.1 & 0.14 \\
0.7\,m & 256 & 23.5 & 11.8 & 0.00 & 12.3 & 12.4 & 0.00 & 6.2 & 13.1 & 0.14 \\
0.8\,m & 64 & 25.0 & 11.8 & 0.00 & 13.5 & 12.4 & 0.00 & 6.5 & 13.1 & 0.03 \\
0.8\,m & 128 & 23.8 & 11.8 & 0.00 & 12.7 & 12.4 & 0.00 & 6.2 & 13.1 & 0.03 \\
\textbf{0.9\,m} & \textbf{64} & 24.4 & 11.8 & 0.00 & 13.5 & 12.5 & 0.00 & 6.5 & 13.2 & 0.00 \\
1.0\,m & 64 & 24.1 & 11.8 & 0.00 & 13.5 & 12.5 & 0.00 & 6.5 & 13.3 & 0.00 \\
\bottomrule
\end{tabular}}
\end{table*}

\end{document}